\documentclass{article}
\usepackage{iclr2027_conference,times}

\usepackage{amsmath,amsfonts,bm}

\def\eqref#1{equation~\ref{#1}}

\def\1{\bm{1}}

\DeclareMathAlphabet{\mathsfit}{\encodingdefault}{\sfdefault}{m}{sl}
\SetMathAlphabet{\mathsfit}{bold}{\encodingdefault}{\sfdefault}{bx}{n}

\usepackage[hidelinks]{hyperref}
\usepackage{url}
\usepackage{amsmath,amssymb,amsthm,mathtools}
\usepackage{booktabs}
\usepackage{graphicx}
\usepackage{microtype}
\usepackage{placeins}

\newtheorem{theorem}{Theorem}
\newtheorem{lemma}{Lemma}
\newtheorem{proposition}{Proposition}
\newtheorem{corollary}{Corollary}
\theoremstyle{remark}

\newtheorem{example}{Example}
\theoremstyle{plain}
\newtheorem{definition}{Definition}

\newcounter{apxdefinition}[section]
\newcounter{apxassumption}[section]
\newcounter{apxlemma}[section]
\newcounter{apxproposition}[section]
\newcounter{apxtheorem}[section]
\newcounter{apxcorollary}[section]
\newcounter{apxremark}[section]

\newcommand{\apxstatement}[4]{%
  \par\medskip\refstepcounter{#1}\label{#2}%
  \noindent\textbf{#3~\csname the#1\endcsname\ (#4).}\ }

\DeclareMathOperator{\Nfrak}{\mathfrak{N}}

\newcommand{\Dcap}{D^{\mathrm{cap}}}
\newcommand{\Dreal}{D^{\mathrm{real}}}

\title{How Expressive Are\\
Spike-Driven Transformers?\\
An Image-Capped Finite-Trace Analysis}

\author{%
Xinzhe Yuan\thanks{Equal contribution.}\\
Harbin Institute of Technology\\
China
\And
Xiang Peng\footnotemark[1]\\
Harbin Institute of Technology\\
China
\AND
Jianshu Zhang\\
Shanghai Artificial\\
Intelligence Laboratory\\
Shanghai Jiao Tong University\\
China
\And
Xinyue Liu\\
Huazhong Agricultural\\
University\\
China
\And
Huan Xiong\thanks{Corresponding author.}\\
Harbin Institute of Technology\\
China
}

\hypersetup{
  pdftitle={How Expressive Are Spike-Driven Transformers? An Image-Capped Finite-Trace Analysis},
  pdfauthor={Xinzhe Yuan, Xiang Peng, Jianshu Zhang, Xinyue Liu, Huan Xiong}
}

\iclrfinalcopy
\begin{document}

\maketitle

\begin{abstract}
We study the expressive power of spike-driven Transformers beyond conventional linear-region counting. Once spiking dynamics map continuous inputs to finite states, downstream Transformer layers need not create new input regions to realize different functions; instead, expressivity depends on how these states can be distinguished and recombined. We formalize this effect through \emph{region-combination capacity}, which counts the finite interaction traces assignable to fixed LIF-induced input regions as downstream parameters vary. Our analysis reveals two fundamental bottlenecks. First, shared branches cannot assign their global state alphabets independently across tokens, imposing a state-exposure constraint. Second, multiplicative interactions can collapse distinct operand pairs into the same score. Together, these effects yield a two-budget attention envelope
$D_{\mathrm{real}}\le \min\{L_{QK},L_S\}$, separating branch-side
and score-side constraints. We compose these constraints through attention,
gated FFNs, residual paths, and depth to obtain a full-network capacity bound.
Finite calculations test branch exposure, product distinguishability,
the envelope crossover, and tightness. Static profiles diagnose the active
budget, while a frozen SDT-V3 recovery study examines product collisions on
real data. The resulting
framework characterizes how shared branches and multiplicative
interactions constrain finite-trace expressivity.
\end{abstract}

\section{Introduction}
\label{sec:intro}

Spiking neural networks (SNNs) have been widely studied for image recognition, event-based perception, and neuromorphic computing. Unlike artificial neural networks (ANNs), which communicate through high-precision activations, SNNs use sparse binary events to support event-driven computation, enabling low-latency and energy-efficient inference \citep{Tavanaei2019DeepSNN,Roy2019Neuromorphic,Rueckauer2017Conversion,Eshraghian2023Lessons}. More recently, the development of SNNs has expanded beyond conventional architectures adapted from ReLU-based neural networks. Spike-driven Transformers have increasingly been explored for both vision and language modeling, extending the self-attention architecture of \citet{Vaswani2017Attention} to sparse, event-driven computation \citep{Zhou2023Spikformer,Yao2023SDT,Yao2025SDTV3}. These advances suggest a promising route towards energy-efficient Transformer-based vision and language models for edge and resource-constrained deployment \citep{Ferreira2025EdgeSNN,Tang2025Sorbet,Yuan2026SpikingOperators}.

\textbf{However}, the theory needed to explain these models is still at an early stage. Classical ANN theory relates network width, depth, and activation geometry to function approximation and expressive power \citep{Cybenko1989,Hornik1991,Montufar2014,Telgarsky2016}, whereas most existing analyses of SNN expressivity focus on temporal coding or feed-forward architectures \citep{Maass1997,MaassMarkram2004,Mostafa2018Temporal,Comsa2022Temporal,Stockl2021TwoSpikes}. Recent work characterizes discrete-time LIF-SNNs as piecewise-constant functions over polyhedral input regions and studies spiking self-attention through approximation and effective dimension \citep{Nguyen2025TimeToSpike,Guo2026EffectiveDimension}. These perspectives, however, do not directly quantify the finite interaction traces jointly realizable through shared spiking branches and multiplicative attention.

Count decoding maps a $T$-step binary spike train to only $T+1$ scalar values. Self-attention, however, constructs $s^2$ query--key interactions from $s$ tokens, suggesting that multiplicative interactions may substantially enlarge the combinatorial expressivity available to these finite-valued representations. Such an expressive gain, however, is not automatic. Because the same query and key mappings are shared across tokens, their values cannot be assigned independently to individual attention entries. Moreover, distinct and reachable operand pairs may still collapse to the same value after a dot or Hadamard product. For example, a zero query maps every key to the same raw dot-product score. This leads to the central question of this work: \textbf{how much combinatorial expressivity can a spike-driven Transformer realize from finite spike states, and what limits its growth through attention and depth?}

\begin{figure}[t]
  \centering
  \includegraphics[width=\textwidth]{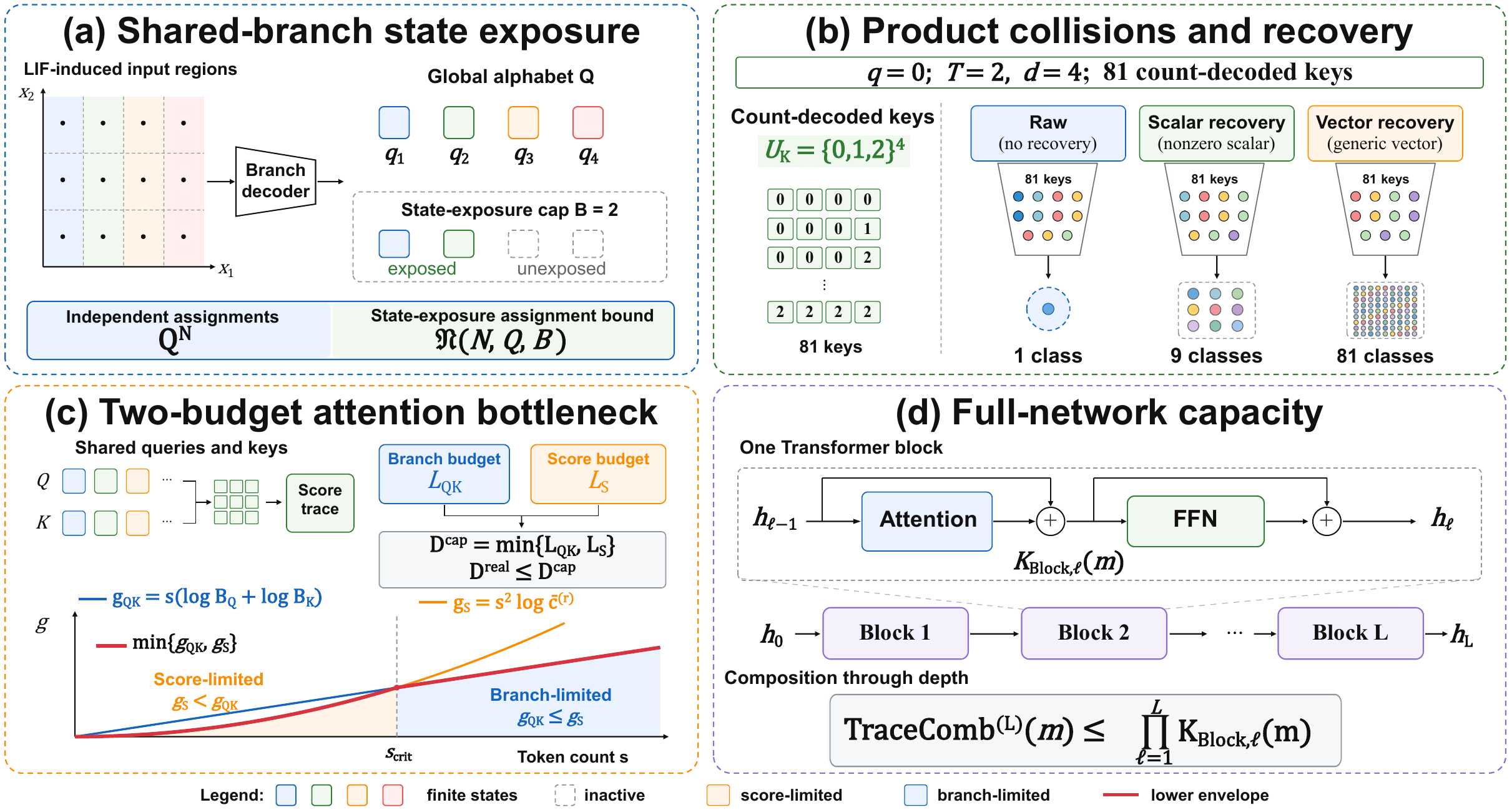}
\caption{Overview of the proposed expressivity analysis for spike-driven Transformers.}
  \label{fig:overview}
\end{figure}

Linear-region analysis alone, however, becomes too coarse to characterize the expressive power of spiking Transformers. It measures expressivity through the partition of the continuous input space induced by activation boundaries. For a fixed spiking front end exposing the complete finite state to downstream layers, two inputs with the same state cannot be separated by subsequent processing \citep{Nguyen2025TimeToSpike}. Consequently, the number of linear regions becomes insensitive to the downstream architecture, even though subsequent layers can still realize different functions by recombining the states associated with these regions. To capture this complementary source of expressivity, we define \emph{region-combination capacity}. For fixed LIF-induced input regions, it counts the finite interaction traces that can be jointly assigned to those regions as downstream parameters vary. This shifts the analysis from counting input regions to quantifying the interaction traces realizable across the architecture. As illustrated in Figure~\ref{fig:overview},
a shared branch first determines which states can coexist,
multiplication then determines which operand pairs remain
distinguishable, and the surviving distinctions are finally composed through attention and depth.

Our analysis identifies two distinct sources of expressive loss. Across an architecture family, a branch may realize a global alphabet of $Q$ states, yet under any single shared parameterization only $B$ of them may be exposed simultaneously. This \emph{branch bottleneck} already eliminates many nominal state assignments. A second loss arises during multiplication, where distinct query--key operand pairs may collapse to the same score. At the level of a single attention head, these two constraints induce two necessary budgets. The branch budget $L_{QK}$ bounds jointly realizable query/key assignments, while $L_S$ bounds score-quotient assignments. Hence,
$$
D^{\mathrm{real}}
\leq
\min\{L_{QK},L_S\}.
$$
The smaller term explains why pairwise interaction does not necessarily yield pairwise growth in expressivity. In the \emph{score-limited} regime, richer recovery can enlarge the capacity envelope by separating product collisions. In the \emph{branch-limited} regime, enlarging the score alphabet leaves
the envelope unchanged, although realized trace counts may still increase. Pair-injective recovery preserves every jointly realizable Q/K assignment in the complete score trace, leaving branch realizability as the remaining constraint. We establish the same operand-versus-product principle for gated FFNs and propagate it through value projections, residual paths, complete blocks, and depth. For homogeneous count-decoded models, this yields the full-network upper bound $\log \operatorname{TraceComb}^{(L)} = O\!\left(msLD\log(T+1)\right)$. Our contributions are:

\begin{itemize}
    \item \textbf{An architecture-level formulation of finite-trace expressivity.}
    We introduce region-combination capacity to count the finite interaction
    traces jointly realizable over fixed LIF-induced input regions,
    capturing architectural expressivity beyond conventional region counting.

    \item \textbf{Two structural bottlenecks and their interaction.}
    We identify two structural bottlenecks in SNN Transformers and show how
    their interaction determines the attention envelope, explaining when
    recovery can enlarge this envelope and when it remains constrained by
    shared-state exposure.

    \item \textbf{Full-network composition and empirical validation.}
    We extend the finite-trace analysis through attention, gated FFNs, residual
    paths, and depth to obtain a full-network expressivity bound.
    We further validate the predicted
    bottlenecks and their operating regimes through experiments.
\end{itemize}

\section{Related Work}
\label{sec:related}

\paragraph{Spike-driven Transformers.}
Recent SNN research has extended spike-based computation from conventional architectures to Transformers, including spike-driven attention, redesigned residual connections, hierarchical backbones, and increasingly complex token interactions \citep{Zhou2023Spikformer,Zhou2023Spikingformer,Yao2023SDT,Yao2024SDTV2,Shi2024SpikingResformer,Zhou2024QKFormer,Zhou2024SEMM,Yao2025SDTV3}. These models introduce shared query--key branches and multiplicative interactions that are absent from standard feed-forward SNNs. Existing theoretical studies have mainly focused on approximation properties or effective dimension \citep{Guo2026EffectiveDimension}, while the finite-state expressivity of these interaction mechanisms remains largely unexplored.

\paragraph{Linear-region expressivity.}
Linear-region analysis characterizes neural-network expressivity through the partition of the input space induced by nonlinear activations, with classical results establishing how width and depth affect region complexity in ReLU networks \citep{Montufar2014,Telgarsky2016,HuZhang2018NearlyTight,Xiong2020LinearRegions,HaninRolnick2019Patterns}. This perspective has recently been extended to discrete-time LIF-SNNs, which realize piecewise-constant functions over polyhedral regions \citep{Nguyen2025TimeToSpike}. However, once the continuous input has been converted into finite spike states, downstream layers need not create new input-space regions to realize different functions. Conventional region counting therefore becomes too coarse for spike-driven Transformers. Our work instead studies how these existing finite states remain distinguishable and are recombined through attention, gated interactions, and depth.

\section{Preliminaries}
\label{sec:prelim}

Before introducing our theoretical framework, we review the basic SNN neuron model and the existing linear-region results underlying our analysis. We begin with the discrete-time leaky integrate-and-fire (LIF) neuron.

\paragraph{LIF dynamics and spike regions.}
The leaky integrate-and-fire (LIF) neuron is a standard spiking neuron model in which the membrane potential integrates incoming signals over time with leakage and emits a binary spike once a threshold is reached. For a token $x\in\mathbb R^n$, let $z(x)=\langle w,x\rangle+b$. A constant-drive, soft-reset LIF neuron \citep{Gerstner2014NeuronalDynamics} evolves for $t\in[T]:=\{1,\ldots,T\}$ as
\begin{equation}
s(t;x)=H\!\left(\beta u(t-1;x)+z(x)-\vartheta\right),\qquad
u(t;x)=\beta u(t-1;x)+z(x)-\vartheta s(t;x),
\label{eq:lif}
\end{equation}
where $u(t;x)$ is the membrane potential, $s(t;x)\in\{0,1\}$
is the emitted spike, $\vartheta>0$ is the firing threshold,
$\beta\in(0,1]$ is the leakage factor, and
$H(v)=\mathbf1\{v\ge0\}$. The initial membrane potential
$u(0;x)=u_0$ is independent of $x$.

Following common practice in modern SNNs \citep{Rueckauer2017Conversion, direct_input_3_wu_2019, trainable_membrane_constant_2021}, we consider direct input coding, in which the same analog input is presented to the network at each simulation step. Compared with rate or temporal encoding, direct coding avoids the additional discretization and stochasticity introduced by an input encoder, allowing the analysis to focus on the representational effect of the spiking dynamics themselves \citep{Nguyen2025TimeToSpike}. Under this setting, \citet{Nguyen2025TimeToSpike} established the following linear-region bound for discrete-time LIF neurons.

\begin{lemma}[Single-neuron Time-to-Spike separation;
\citet{Nguyen2025TimeToSpike}]
\label{lem:time-to-spike}
Over $T$ steps, one LIF neuron has at most
\begin{equation}
\rho_T=1+\frac{T(T+1)}2
\label{eq:rho}
\end{equation}
regions on which the complete spike history
$(s(1;x),\ldots,s(T;x))$ is constant, and this bound is attainable.
\end{lemma}

For a branch of $d$ such neurons, let $\kappa_T=T(T+1)/2$. The corresponding branch-level region bound is
\begin{equation}
R(n,d,T):=
\begin{cases}
\displaystyle\sum_{i=0}^{n}\binom{d}{i}\kappa_T^i, & d\ge n,\\[3pt]
\rho_T^d, & d<n.
\end{cases}
\label{eq:reach}
\end{equation}

\paragraph{Temporal decoding and recovery.}
Let $S\in\{0,1\}^{d\times T}$ record the spikes of $d$ neurons
over $T$ steps, and let $a=(a_1,\ldots,a_T)^\top$ be a fixed
temporal decoder.
\begin{equation}
\Lambda_a(S)=Sa,\qquad
\Sigma(a)=\left\{\sum_{t=1}^Ta_t\epsilon_t:
\epsilon_t\in\{0,1\}\right\},\qquad
\sigma(a)=|\Sigma(a)|.
\label{eq:decoder}
\end{equation}
The decoded branch lies in the nominal grid $\Sigma(a)^d$, and every
realized spike set $\mathcal S$ satisfies $|\Lambda_a(\mathcal S)|\le\min\{|\mathcal S|,\sigma(a)^d\}$.
Count decoding has $\sigma(\mathbf1_T)=T+1$, whereas
distinct-subset-sum weights preserve all $2^T$ binary histories.
These alphabet sizes characterize the finite states retained after
temporal decoding, rather than the number of input regions. In this paper, we further consider three recovery maps:
\begin{equation}
D_0(S)=Sa,\qquad
D_z(S)=Sa-z\mathbf1_d,\qquad
D_c(S)=Sa+\mathbf c.
\label{eq:recovery}
\end{equation}
These maps correspond to raw decoding, scalar zero-point recovery,
and vector shift recovery, respectively, where $\mathbf1_d$
is the all-ones vector. At the theorem level, we allow
$z\in\mathbb R$ and $c\in\mathbb R^d$; integer zero-points
are also covered by the results in Section~\ref{sec:product-quotient}.
The selected recovery parameters remain fixed during capacity counting.

\section{Theory: From Linear Regions to Transformer Capacity}
\label{sec:main}

With these preliminaries in place, we now turn to our theoretical framework for characterizing the expressive capacity of spike-driven Transformers. Existing linear-region analysis describes how the spiking front end partitions the continuous input space, but this partition alone is insufficient to characterize the downstream Transformer architecture once the representation has become finite-valued. We therefore shift the object of analysis from the number of input-space regions to the finite behaviors that can be realized on these fixed regions. Specifically, we first define the corresponding region-combination capacity, then analyze how shared branch parameters and multiplicative interactions restrict the available distinctions, and finally compose these constraints through attention, gated FFNs, residual paths, and depth.

\subsection{Region-combination capacity on fixed regions}
\label{sec:region-combination}

Let $\phi$ denote the parameters of the LIF layers that induce the
input-space regions characterized by the linear-region result in
Lemma~\ref{lem:time-to-spike}. We refer to these layers collectively as the
\emph{spiking front end}. As characterized by the
linear-region result above, this front end induces a finite partition
of the full-sequence input space,
$\mathcal P_\phi=\{R_i^\phi\}_{i=1}^{m_\phi}$, where
$m_\phi=|\mathcal P_\phi|$, such that the complete finite state exposed to downstream modules is
constant within each region. For the LIF front end considered here,
Equation~\ref{eq:reach} gives the region bound for each
LIF branch used in this construction. When spike timing is retained and used by later
modules, it is included as part of this finite state.

We further fix an observation $\pi$ that records the selected finite
interaction trace in a common finite alphabet $\mathcal Z_\pi$. For a
given downstream parameter realization $\psi$, every region $R_i^\phi$
is assigned one finite trace. Collecting these traces over all regions
gives one complete region-to-trace assignment.

Let $F_{\phi,\psi}$ denote the network computation with front-end
parameters $\phi$ and downstream parameters
$\psi\in\Theta_{\mathrm{down}}(\phi)$, where
$\Theta_{\mathrm{down}}(\phi)$ is the admissible downstream
parameter set. The integer $m$ bounds the number of front-end regions.

\begin{definition}[Region-combination capacity]
\label{def:comb}
For an architecture $\mathcal A$ and a fixed observation $\pi$, define
\begin{align}
\Gamma_{\phi,\psi}(\mathcal P_\phi)
&:=\bigl(\pi(F_{\phi,\psi}(R_1^\phi)),\ldots,
\pi(F_{\phi,\psi}(R_{m_\phi}^\phi))\bigr),\nonumber\\
\operatorname{TraceComb}_{m}(\mathcal A;\pi)
&:=\sup_{\substack{\phi:\,|\mathcal P_\phi|\le m}}
\left|\left\{\Gamma_{\phi,\psi}(\mathcal P_\phi):
\psi\in\Theta_{\mathrm{down}}(\phi)\right\}\right|.
\label{eq:comb}
\end{align}
\end{definition}

Here $\pi(F_{\phi,\psi}(R_i^\phi))$ denotes the common observed
trace for inputs in $R_i^\phi$.

For each fixed front end, $\operatorname{TraceComb}_{m}$ counts the
region-to-trace assignments realizable by varying the downstream
parameters, and then takes the supremum over admissible front ends.
Under a fixed trace-to-output map, only a new image adds an output assignment
(Corollary~\ref{cor:apx-output}; Appendix~\ref{app:b7-output}).

\subsection{State exposure under a shared branch}
\label{sec:branch-capacity}

The first restriction arises from state coexistence. Across all parameterizations, a branch family may realize $Q$ distinct states, whereas any single shared realization may expose only $B\le Q$ of them simultaneously. For branch $b$, let $n_b$ be its input dimension, $d_b$ its
decoded width, $T_b$ its latency, and $a_b$ its fixed decoder.
Let $U_b(\eta)$ be the set of decoded outputs obtained over
the admissible branch inputs under parameters $\eta$. Define
\begin{align}
Q_b^{\mathrm{nom}}
:= \sigma(a_b)^{d_b},
\qquad
U_b^{\mathrm{glob}}
:= \bigcup_{\eta} U_b(\eta),
\qquad
q_b^{\mathrm{glob}}
:= \lvert U_b^{\mathrm{glob}}\rvert,\\
B_b^{\mathrm{glob}}
:= \sup_{\eta}\lvert U_b(\eta)\rvert,\qquad
\widehat B_b
:= \min\!\left\{
R(n_b,d_b,T_b),\,Q_b^{\mathrm{nom}}
\right\}.
\label{eq:branch-image-cap}
\end{align}
Here $Q_b^{\mathrm{nom}}$ is the nominal decoder-alphabet size,
$q_b^{\mathrm{glob}}$ is the number of states realized somewhere in the
branch family, and $B_b^{\mathrm{glob}}$ is the maximum number of states
that can be exposed by a single realization. We refer to this
simultaneous-state limit as the \emph{branch state-exposure cap}.
The bound $\widehat B_b$ assumes that branch $b$ follows the
constant-drive dynamics in Equation~\ref{eq:lif}.

\begin{proposition}[Image-capped branch assignments]
\label{prop:branch}
Every admissible branch realization satisfies
\begin{equation}
|U_b(\eta)|\le B_b^{\mathrm{glob}}
\le\min\{R(n_b,d_b,T_b),q_b^{\mathrm{glob}}\}
\le\widehat B_b.
\label{eq:branch-budget}
\end{equation}
For $N\ge1$ fixed input slots evaluated with the same branch
parameters, the number of output assignments obtained by
varying those parameters is at most
\begin{equation}
\Nfrak(N;Q,B):=
\sum_{j=1}^{\min\{N,B\}}\binom Qj j!\,S(N,j),
\label{eq:Nfrak}
\end{equation}
where $(Q,B)=(q_b^{\mathrm{glob}},B_b^{\mathrm{glob}})$ and
$S(N,j)$ is the Stirling number of the second kind.
\end{proposition}

Equation~\ref{eq:Nfrak} counts all slot assignments using at most $B$ of $Q$
labels, giving an upper bound for a shared branch. When the exact quantities
$q_b^{\mathrm{glob}}$ and $B_b^{\mathrm{glob}}$ are unavailable, replacing them
with $(Q_b^{\mathrm{nom}},\widehat B_b)$ gives a computable closed-form relaxation.

\begin{example}[State-exposure caps versus independent assignments]
An image-capped alphabet with $Q=3$, $B=2$, and four shared slots has
$\Nfrak(4;3,2)=45$ admissible assignments, compared with $3^4=81$
independent assignments. The missing $36$ require all three states to
coexist. This illustrates the state-exposure cap; it does not imply that a
particular LIF branch realizes all $45$ remaining assignments.
\end{example}

\begin{corollary}[Per-slot envelope growth]
\label{cor:per-atom}
For fixed integers $Q\ge B\ge1$ and natural logarithms,
\begin{equation}
\lim_{N\to\infty}\frac1N\log\Nfrak(N;Q,B)=\log B.
\label{eq:per-atom}
\end{equation}
\end{corollary}

Corollary~\ref{cor:per-atom} shows that $B$ controls the asymptotic per-slot growth of the assignment envelope. When only the nominal relaxation is available, $\log\widehat B_b$ gives the corresponding computable upper rate. The branch-side analysis determines which finite states can be exposed simultaneously, but not whether they remain distinguishable after interaction. We next study the additional loss introduced by multiplication.

\subsection{Distinction survival under multiplication}
\label{sec:product-quotient}

Even when two operands are available, their identities need not survive
their interaction: different operand pairs may produce the same product.
Let $U_q,U_k\subseteq\mathbb R^d$ be finite alphabets of sizes
$M_q,M_k$, and let $C_{\cdot}^{(r)}$ and $C_{\odot}^{(r)}$ denote the
numbers of distinct dot and Hadamard products under a fixed recovery
rule $r\in\{0,z,c\}$ from Equation~\ref{eq:recovery}. For shifted recovery, we consider independently chosen scalar
shifts $(z_q,z_k)$ or vector shifts $(c_q,c_k)$ that are generic, i.e.,
outside a finite union of proper affine subspaces of the corresponding
joint parameter space.

\begin{theorem}[Product distinguishability under recovery]
\label{thm:product-quotients}
For raw decoding and generic independent shifts, respectively,
\begin{align}
C_{\cdot}^{(0)}
=|\{u^\top v:u\in U_q,v\in U_k\}|,\qquad C_{\cdot}^{(c)}=M_qM_k.\nonumber\\
C_{\cdot}^{(z)}
=|\{(u^\top v,\mathbf1^\top u,\mathbf1^\top v):
u\in U_q,v\in U_k\}|,\label{eq:dot-quotient}\
\end{align}
For the Hadamard channel,
\[C_{\odot}^{(0)}
=|\{u\odot v:u\in U_q,v\in U_k\}|,\qquad
C_{\odot}^{(z)}=C_{\odot}^{(c)}=M_qM_k.\]

Independent integer scalar zero-points outside the exceptional sets
also attain the scalar-shift quantities. Consequently,
$C^{(0)}\le C^{(z)}\le C^{(c)}$ for the corresponding generic choices.
\end{theorem}

For scalar dot recovery,
$(u-z_q\mathbf1)^\top(v-z_k\mathbf1)
=u^\top v-z_k\mathbf1^\top u-z_q\mathbf1^\top v+dz_qz_k$,
which explains the three invariants in Equation~\ref{eq:dot-quotient}.
Independent vector shifts can separate every ordered pair, whereas
scalar shifts already suffice for Hadamard products. These assertions
do not automatically extend to tied shifts: when both branches use the
same shift, exchanging their operands still leaves a dot or Hadamard
product unchanged.

For count-decoded alphabets $U_q,U_k\subseteq\{0,\ldots,T\}^d$,
\begin{equation}
C_{\cdot}^{(0)}\le dT^2+1,\qquad
C_{\odot}^{(0)}\le\left|\{ij:i,j\in\{0,\ldots,T\}\}\right|^d.
\label{eq:count-products}
\end{equation}

\begin{example}[A silent query exposes product collisions]
Fix a zero query and all $3^4=81$ count-decoded keys at $T=2$, $d=4$.
Raw dot products give one score; scalar recovery can distinguish the
nine coordinate sums; generic vector recovery distinguishes all $81$
keys.
\end{example}

Recovery can therefore separate existing operands without enlarging
their branch images. Pairwise injectivity determines whether distinct
operand assignments remain distinguishable; joint branch realizability
determines which assignments can occur. We next combine these two aspects
at the level of a complete attention head.

\subsection{The two-budget attention bottleneck}
\label{sec:attention-envelope}

We now combine the two restrictions. A complete attention head must admit
both a shared operand assignment and a compatible array of product
labels. Consider layer $\ell$ with $H$ heads. For a fixed realization
of the preceding blocks, the front-end regions induce finite
states at the input of this layer. Let $m_{\ell-1}$ uniformly
bound the number of distinct such states, and let $s$ be the
number of token positions associated with each state. The branch
and pairwise assignments are evaluated on
\[
N_{\mathrm{tok},\ell}=m_{\ell-1}s,
\qquad
N_{\mathrm{qk},\ell}=m_{\ell-1}s^2
\]
region--token and region--token-pair slots, respectively.
For head $h\in[H]$ and branch $b\in\{Q,K,V\}$,
let $(q_{b,h,\ell},B_{b,h,\ell})$ denote its alphabet size
and state-exposure cap, or their nominal relaxation from
Proposition~\ref{prop:branch}. For fixed recovery $r$, let
$c_{h,\ell}^{(r)}$ be the global product-alphabet size, or its nominal
relaxation computed from Theorem~\ref{thm:product-quotients}, and define
\begin{equation}
\bar c_{h,\ell}^{(r)}
:=\min\{c_{h,\ell}^{(r)},B_{Q,h,\ell}B_{K,h,\ell}\}.
\label{eq:score-cap}
\end{equation}

\begin{theorem}[Two-budget attention envelope]
\label{thm:trace}
Let $D_{h,\ell}^{\mathrm{real},(r)}$ count the jointly realizable
score-quotient assignments across these regions. Then
\begin{equation}
\begin{aligned}
D_{h,\ell}^{\mathrm{real},(r)}
&\le D_{h,\ell}^{\mathrm{cap},(r)}:=\min\{L_{QK,h,\ell},L_{S,h,\ell}\},\\
L_{QK,h,\ell}
&:=\Nfrak(N_{\mathrm{tok},\ell};q_{Q,h,\ell},B_{Q,h,\ell})
   \Nfrak(N_{\mathrm{tok},\ell};q_{K,h,\ell},B_{K,h,\ell}),\\
L_{S,h,\ell}
&:=\Nfrak(N_{\mathrm{qk},\ell};c_{h,\ell}^{(r)},\bar c_{h,\ell}^{(r)}).
\end{aligned}
\label{eq:Dcap}
\end{equation}
We call the envelope \emph{score-limited} when
$L_{S,h,\ell}<L_{QK,h,\ell}$ and \emph{branch-limited} when
$L_{QK,h,\ell}\le L_{S,h,\ell}$.
Including values gives the attention and multi-head upper envelopes
\begin{equation}
K_{\mathrm{Attn},h,\ell}
:=D_{h,\ell}^{\mathrm{cap},(r)}
\Nfrak(N_{\mathrm{tok},\ell};q_{V,h,\ell},B_{V,h,\ell}),
\qquad
K_{\mathrm{MHA},\ell}:=\prod_{h=1}^H K_{\mathrm{Attn},h,\ell},
\label{eq:attn}
\end{equation}
\end{theorem}
The active budget determines which mechanism can enlarge the certified attention envelope: recovery can raise a score-limited envelope by separating product collisions, whereas increasing the score budget alone cannot raise a branch-limited envelope.

\paragraph{Preservation under pair-injective recovery.}
For fixed $h,\ell$, let $\mathcal A_{QK}$ be the jointly realizable Q/K
assignments on these region--token slots. If the fixed score map is
injective on ordered operand pairs, then
$D_{h,\ell}^{\mathrm{real},(r)}=|\mathcal A_{QK}|$ for the complete score
trace. Thus recovery preserves every realizable operand assignment,
without requiring independent Q/K branches
(Appendix~\ref{app:pair-injective-preservation}).

\begin{corollary}[Asymptotic envelope regimes]
\label{cor:attention-rate}
For fixed $s$, alphabets, and positive state-exposure caps, as
$m_{\ell-1}\to\infty$, the logarithmic rates per retained input state
of $L_{QK}$, $L_S$, and $D^{\mathrm{cap}}$ are
\begin{align}
g_{QK}=s(\log B_{Q,h,\ell}+\log B_{K,h,\ell}),\qquad
g_S=s^2\log\bar c_{h,\ell}^{(r)},\qquad
g_{\mathrm{Attn}}=\min\{g_{QK},g_S\}.
\label{eq:attention-rate}
\end{align}
When the denominator is positive, their crossover occurs at $s_{\mathrm{crit}}=
\frac{\log B_{Q,h,\ell}+\log B_{K,h,\ell}}
{\log\bar c_{h,\ell}^{(r)}}.$
\end{corollary}

Here $g_{\mathrm{Attn}}$ concerns the score-stage envelope before
including values. The crossover $s_{\mathrm{crit}}$ marks where the active attention envelope switches between the branch and score budgets. The attention result identifies the local bottleneck of a single head.
To obtain a network-level capacity bound, we must next determine how the
same distinction-survival principle propagates through the remaining
Transformer components and across depth.

\subsection{From local bottlenecks to full-network capacity}
\label{sec:block-depth}
We now extend the local branch and product bounds to complete Transformer blocks and deep networks. We first account for the finite states propagated through the remaining components of each block, including residual paths, and then compose the resulting assignment bounds across layers. A gated FFN, including the SwiGLU family~\citep{Shazeer2020GLUVariants}, has the same operand-versus-product structure.
For $b\in\{\mathrm{up},\mathrm{gate}\}$, let $U_{b,\ell}$
be its global finite operand alphabet, with
$q_{b,\ell}=|U_{b,\ell}|$ and state-exposure cap $B_{b,\ell}$.
For a fixed coordinate-wise gating function $\chi_\ell$, define
\begin{equation}
q_{\mathrm{FFN},\ell}
:=|\{u\odot\chi_\ell(v):u\in U_{\mathrm{up},\ell},
v\in U_{\mathrm{gate},\ell}\}|,\qquad
B_{\mathrm{FFN},\ell}
:=\min\{q_{\mathrm{FFN},\ell},
B_{\mathrm{up},\ell}B_{\mathrm{gate},\ell}\}.
\label{eq:ffn-alphabet}
\end{equation}
The post-product assignment count has the envelope
\begin{align}
K_{\mathrm{FFN},\ell}:=\min\{
\Nfrak(N_{\mathrm{tok},\ell};q_{\mathrm{FFN},\ell},
B_{\mathrm{FFN},\ell}),\nonumber
\Nfrak(N_{\mathrm{tok},\ell};q_{\mathrm{up},\ell},B_{\mathrm{up},\ell})
\Nfrak(N_{\mathrm{tok},\ell};q_{\mathrm{gate},\ell},B_{\mathrm{gate},\ell})\}.
\label{eq:ffn}
\end{align}
For a standard finite-state MLP with one retained output branch, use
\begin{equation}
K_{\mathrm{FFN,std},\ell}
:=\Nfrak(N_{\mathrm{tok},\ell};
q_{\mathrm{FFN,std},\ell},B_{\mathrm{FFN,std},\ell}).
\label{eq:standard-ffn}
\end{equation}
Here $q_{\mathrm{FFN,std},\ell}$ and
$B_{\mathrm{FFN,std},\ell}$ are the alphabet size and
state-exposure cap of the retained output branch.
If the operands are retained separately, we use the corresponding branch-side assignment count instead of the post-product envelope.

For the network bound, $\pi$ records each head's score quotient and value
states, FFN product states, and any additional residual or post-spike states
across layers, but not separate copies of the Q/K or up/gate operands.

Let $K_{\mathrm{res},\ell}$ and $K_{\mathrm{post},\ell}$ bound
additional residual-state assignments and assignments of an
optional spike-recovered output module, conditional on
the preceding retained states. A fixed residual copy or fixed projection
contributes $1$; a trainable path that changes subsequent finite states
must be counted unless its effects are already included.
We write each layerwise factor as a function of $m$ by evaluating
its assignment bound on at most $m$ retained input states;
in particular, $N_{\mathrm{tok}}=ms$ and
$N_{\mathrm{qk}}=ms^2$. Define
{\small\begin{equation}
K_{\mathrm{Block},\ell}(m):=
K_{\mathrm{res},\ell}(m)
\left[\prod_{h=1}^H K_{\mathrm{Attn},h,\ell}(m)\right]
K_{\mathrm{FFN},\ell}(m)K_{\mathrm{post},\ell}(m).
\label{eq:block}
\end{equation}}

\begin{theorem}[Deep SNN-Transformer capacity]
\label{thm:network}
Consider
$\mathrm{Trans}^{(L)}
=\mathrm{Block}_L\circ\cdots\circ\mathrm{Block}_1$,
and let $m_0$ be the front-end region budget in
Definition~\ref{def:comb}. Assume the stated factors uniformly bound all
compatible next-layer extensions of each retained-trace prefix
(Appendix~\ref{app:transformer-proofs}). If layer $\ell$ receives at most $m_{\ell-1}\le m_0$
distinct finite states induced by the front-end regions, then
{\small\begin{equation}
\operatorname{TraceComb}^{(L)}(m_0)
\le\prod_{\ell=1}^L K_{\mathrm{Block},\ell}(m_{\ell-1})
\le\prod_{\ell=1}^L K_{\mathrm{Block},\ell}(m_0).
\label{eq:network}
\end{equation}}
Here $\operatorname{TraceComb}^{(L)}$ denotes
Definition~\ref{def:comb} for the prescribed retained-trace observation.
For homogeneous layers, the last term is
$[K_{\mathrm{Block}}(m_0)]^L$.
\end{theorem}

Equation~\ref{eq:network} composes the surviving finite distinctions across depth: each block extends the assignments preserved by the preceding blocks. Complete proofs are given in Appendix~\ref{app:complete-proofs}.

\begin{corollary}[Homogeneous count-decoded envelope]
\label{cor:resource-scaling}
Consider homogeneous count-decoded blocks of width $D$, latency $T$,
and FFN expansion ratio $\gamma$, with $m=m_0$.
The total Q/K/V widths are $D$ each, and the up/gate widths are $\gamma D$
each. Assume that the retained trace factors through these codes and their
products, with no additional independently variable residual or post-spike
states. Then
\begin{equation}
\log\operatorname{TraceComb}^{(L)}(m)
\le
(3+2\gamma)msLD\log(T+1)
=
O\!\left(msLD\log(T+1)\right).
\label{eq:readable-scaling}
\end{equation}
\end{corollary}

This nominal-alphabet relaxation gives a simple resource-dependent
envelope. An asymptotic attainment construction using persistent
slot-specific tags and injective recovery is given in
Appendix~\ref{app:attainment-resource}.

\paragraph{Fixed-resource envelope comparisons.}
Let $P$ denote the parameter count and $U$ the number of
neuron updates. For fixed $m,s,\gamma$ and shared resource-model constants, substituting
$P\propto LD^2$ or $U\propto LTD$ into
Equation~\ref{eq:readable-scaling} gives the comparison scores
\begin{equation}
S_P=\sqrt L\log(T+1),\qquad
S_U=\frac{\log(T+1)}{T}.
\label{eq:resource-scaling-main}
\end{equation}
These scores compare the certified capacity envelopes under matched resource models.

\section{Experiments}
\label{sec:numeric}

In this section, we evaluate the two predicted bottlenecks along four
complementary steps. First, we test whether product collisions occur in learned
attention states of a trained spike-driven Transformer. Second, we test
class readability from recovered scores of the same frozen representation.
Third, we isolate the independent restriction imposed by
shared-state exposure. Finally, exact finite-model experiments test when
recovery enlarges the two-budget envelope and when it instead increases
realizable traces below an unchanged branch-limited bound.

\begin{figure}[t]
\centering
\includegraphics[width=\textwidth]{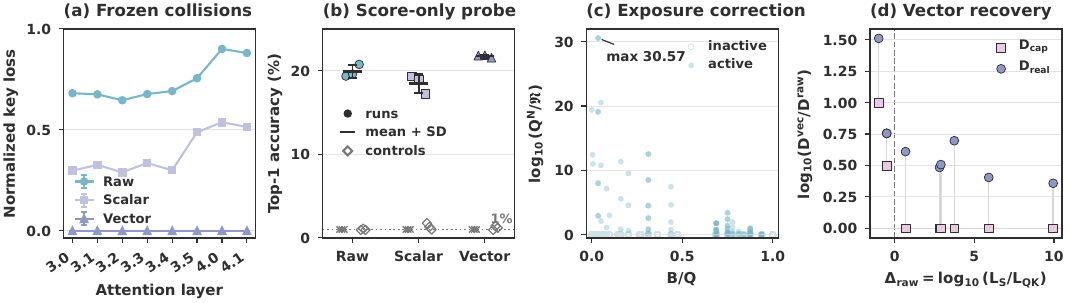}
\caption{Evidence for product-collision and shared-state bottlenecks in learned
and controlled finite models.}
\label{fig:core-experiments}
\end{figure}
\paragraph{Product collisions in learned attention states.}
We evaluate SDT-V3-S and SDT-V3-L~\citep{Yao2025SDTV3}, both trained
from scratch on ImageNet-1K for 300 epochs and frozen during evaluation.
From the same 2,000 images in a fixed 100-class ImageNet subset, we analyze
post-MultiSpike Q/K count states under raw multiplication and fixed
scalar/vector recovery as an offline diagnostic. For a query with $M>1$ distinct keys, normalized
distinct-key loss is $(M-C_r)/(M-1)$, where $C_r$ is the number of distinct
scores. For SDT-V3-S, across eight attention layers, raw loss is
$0.646$--$0.901$, compared with $0.290$--$0.537$ after scalar recovery;
vector recovery yields no detected collisions
(Figure~\ref{fig:core-experiments}(a)). Thus, multiplication merges
distinctions already present in learned Q/K states, while recovery separates
them without modifying the branches. SDT-V3-L results and additional
robustness checks are reported in Appendix~\ref{app:b6}.
\paragraph{Do recovered distinctions remain class-readable?}
We train identical MLP readouts on the final-layer $16\times16$ score
submatrices over 16 fixed spatial positions per head, using a
10,000/2,000/2,000 train/dev/test split; only the readout is trained. Test
Top-1 over three runs is $(19.90\pm0.75)\%$, $(18.47\pm1.12)\%$, and
$(21.73\pm0.16)\%$ for raw, scalar, and vector scores, respectively
(mean $\pm$ sample SD; Figure~\ref{fig:core-experiments}(b)). Vector recovery
improves the mean by 1.83 percentage points over raw, while constant-feature
and sample-shuffle controls remain near the $1\%$ chance level. Full probe
protocols and controls are in Appendix~\ref{app:b6}.
\paragraph{Shared-state restrictions beyond product collisions.}
Recovery separates colliding products but cannot increase how many states a
shared branch exposes simultaneously. Comparing $Q^N$ with
$\Nfrak(N;Q,B)$ over 960 analytic settings, the state-exposure constraint
reduces the independent-slot envelope by up to 30.57 orders of magnitude
(attained at $n<d$; Figure~\ref{fig:core-experiments}(c)). Hence, even collision-free scoring
cannot realize state combinations that shared branches never expose together.
Finite-size state-exposure and complete-alphabet recovery analyses are
reported in Appendices~\ref{app:b1}--\ref{app:b2}.
\paragraph{When does recovery enlarge expressivity?}
Across 240 finite configurations, recovery enlarges the envelope in 41
score-limited cases and leaves it unchanged in 199 branch-limited cases
(Appendix~\ref{app:b3}). Exact enumeration of ten capped models further shows
that vector recovery can increase realizable score traces even below an
unchanged branch-limited envelope
(Figure~\ref{fig:core-experiments}(d)). Vector-shift dot and recovered
Hadamard products attain their corresponding envelopes in the tested finite
models (Appendix~\ref{app:b4}). Thus, recovery removes product collisions
locally, whereas enlargement of the attention envelope additionally depends on
which budget is active.

\paragraph{Supplementary finite-model checks.}
On the 81-key alphabet $U_K=\{0,1,2\}^4$ with a silent query, raw,
scalar-recovered, and vector-recovered dot scores retain 1, 9, and 81 classes,
respectively. With recovery and readout jointly optimized, vector-dot accuracy
reaches $(97.3\pm2.2)\%$ over five seeds on the same complete alphabet,
while raw and scalar readouts reach their class-based ceilings
(Appendix~\ref{app:b2}). For independent Q/K assignments from $\{0,1\}^2$
with $m=1$, $s=2$, and $B_Q=B_K=4$, exact enumeration gives 45 raw score
traces against an envelope of 81; vector recovery attains its enlarged
envelope of 256 (Appendix~\ref{app:b4}). These checks distinguish local
score separation from joint trace realizability.
Architecture profiles and trained-model protocols and controls appear in
Appendices~\ref{app:b5}--\ref{app:b6}.

\section{Conclusion}

We studied spike-driven Transformer expressivity from a finite-trace
perspective and identified two distinct structural bottlenecks: shared branches
restrict which states can be exposed jointly, while multiplicative interactions
can collapse distinctions already present in those states. Their interaction
yields a two-budget attention envelope with branch- and score-limited regimes,
while composition through depth gives a full-network capacity bound for
homogeneous count-decoded models. Recovery can increase realizable score traces without enlarging
a branch-limited attention envelope. Finite-model analyses and frozen-model
experiments support these distinctions, connecting the structural theory to
learned representations.

\subsection*{AI use statement}

Generative AI tools were used to assist with writing and language polishing, as well as with the implementation and debugging of experimental code used to empirically validate the theoretical results presented in this paper. The theoretical development, mathematical derivations, and scientific conclusions were conducted and verified by the authors.

\subsection*{Ethics and reproducibility statement}

The experiments use finite enumeration and a fixed subset of a public image
benchmark. The supplementary material records the finite counting procedures,
data split, recovery protocol, sampling protocol, and controls. No personally identifying data are introduced by this work.

\bibliographystyle{iclr2027_conference}
\bibliography{references}

@article{Ferreira2025EdgeSNN,
  author  = {Ferreira, Pietro M. and Wang, Siqi and Gao, Yueyuan and Benlarbi-Delai, Aziz},
  title   = {A Comparative Review of Deep and Spiking Neural Networks for Edge {AI} Neuromorphic Circuits},
  journal = {Frontiers in Neuroscience},
  volume  = {19},
  pages   = {1676570},
  year    = {2025},
  doi     = {10.3389/fnins.2025.1676570}
}

@inproceedings{direct_input_3_wu_2019,
  author    = {Wu, Yujie and Deng, Lei and Li, Guoqi and Zhu, Jun and Xie, Yuan and Shi, Luping},
  title     = {Direct Training for Spiking Neural Networks: Faster, Larger, Better},
  booktitle = {Proceedings of the AAAI Conference on Artificial Intelligence},
  volume    = {33},
  pages     = {1311--1318},
  year      = {2019},
  doi       = {10.1609/aaai.v33i01.33011311},
  url       = {https://ojs.aaai.org/index.php/AAAI/article/view/3929}
}

@inproceedings{trainable_membrane_constant_2021,
  author    = {Fang, Wei and Yu, Zhaofei and Chen, Yanqi and Masquelier, Timoth{\'e}e and Huang, Tiejun and Tian, Yonghong},
  title     = {Incorporating Learnable Membrane Time Constant to Enhance Learning of Spiking Neural Networks},
  booktitle = {2021 IEEE/CVF International Conference on Computer Vision (ICCV)},
  pages     = {2641--2651},
  year      = {2021},
  doi       = {10.1109/ICCV48922.2021.00266}
}

@inproceedings{Yuan2026SpikingOperators,
  author    = {Yuan, Xinzhe and Peng, Xiang and Gu, Bin and Xiong, Huan},
  title     = {Plug-and-Play Spiking Operators: Breaking the Nonlinearity Bottleneck in Spiking Transformers},
  booktitle = {Proceedings of the 43rd International Conference on Machine Learning},
  year      = {2026},
  doi       = {10.48550/arXiv.2605.20289},
  url       = {https://arxiv.org/abs/2605.20289},
  note      = {Accepted to ICML 2026}
}

@inproceedings{Tang2025Sorbet,
  author    = {Tang, Kaiwen and Yan, Zhanglu and Wong, Weng-Fai},
  title     = {Sorbet: A Neuromorphic Hardware-Compatible Transformer-Based Spiking Language Model},
  booktitle = {Proceedings of the 42nd International Conference on Machine Learning},
  series    = {Proceedings of Machine Learning Research},
  volume    = {267},
  pages     = {58989--59004},
  year      = {2025},
  publisher = {PMLR},
  url       = {https://proceedings.mlr.press/v267/tang25l.html}
}

@article{Cybenko1989,
  author  = {Cybenko, George},
  title   = {Approximation by Superpositions of a Sigmoidal Function},
  journal = {Mathematics of Control, Signals, and Systems},
  volume  = {2},
  number  = {4},
  pages   = {303--314},
  year    = {1989},
  doi     = {10.1007/BF02551274}
}

@article{Hornik1991,
  author  = {Hornik, Kurt},
  title   = {Approximation Capabilities of Multilayer Feedforward Networks},
  journal = {Neural Networks},
  volume  = {4},
  number  = {2},
  pages   = {251--257},
  year    = {1991},
  doi     = {10.1016/0893-6080(91)90009-T}
}

@inproceedings{Montufar2014,
  author    = {Mont{\'u}far, Guido and Pascanu, Razvan and Cho, Kyunghyun and Bengio, Yoshua},
  title     = {On the Number of Linear Regions of Deep Neural Networks},
  booktitle = {Advances in Neural Information Processing Systems},
  volume    = {27},
  year      = {2014},
  url       = {https://papers.nips.cc/paper_files/paper/2014/hash/fa6f2a469cc4d61a92d96e74617c3d2a-Abstract.html}
}

@inproceedings{Telgarsky2016,
  author    = {Telgarsky, Matus},
  title     = {Benefits of Depth in Neural Networks},
  booktitle = {Proceedings of the 29th Annual Conference on Learning Theory},
  series    = {Proceedings of Machine Learning Research},
  volume    = {49},
  pages     = {1517--1539},
  year      = {2016},
  publisher = {PMLR},
  url       = {https://proceedings.mlr.press/v49/telgarsky16.html}
}

@article{HuZhang2018NearlyTight,
  author  = {Hu, Qiang and Zhang, Hao},
  title   = {Nearly-Tight Bounds on Linear Regions of Piecewise Linear Neural Networks},
  journal = {arXiv preprint arXiv:1810.13192},
  year    = {2018},
  doi     = {10.48550/arXiv.1810.13192},
  url     = {https://arxiv.org/abs/1810.13192}
}

@inproceedings{Xiong2020LinearRegions,
  author    = {Xiong, Huan and Huang, Lei and Yu, Mengyang and Liu, Li and Zhu, Fan and Shao, Ling},
  title     = {On the Number of Linear Regions of Convolutional Neural Networks},
  booktitle = {Proceedings of the 37th International Conference on Machine Learning},
  series    = {Proceedings of Machine Learning Research},
  volume    = {119},
  pages     = {10514--10523},
  year      = {2020},
  publisher = {PMLR},
  url       = {https://proceedings.mlr.press/v119/xiong20a.html}
}

@inproceedings{HaninRolnick2019Patterns,
  author    = {Hanin, Boris and Rolnick, David},
  title     = {Deep {ReLU} Networks Have Surprisingly Few Activation Patterns},
  booktitle = {Advances in Neural Information Processing Systems},
  volume    = {32},
  year      = {2019},
  url       = {https://papers.nips.cc/paper_files/paper/2019/hash/9766527f2b5d3e95d4a733fcfb77bd7e-Abstract.html}
}

@book{Gerstner2014NeuronalDynamics,
  author    = {Gerstner, Wulfram and Kistler, Werner M. and Naud, Richard and Paninski, Liam},
  title     = {Neuronal Dynamics: From Single Neurons to Networks and Models of Cognition},
  publisher = {Cambridge University Press},
  year      = {2014},
  isbn      = {9781107447615},
  doi       = {10.1017/CBO9781107447615},
  url       = {https://doi.org/10.1017/CBO9781107447615}
}

@article{Maass1997,
  author  = {Maass, Wolfgang},
  title   = {Networks of Spiking Neurons: The Third Generation of Neural Network Models},
  journal = {Neural Networks},
  volume  = {10},
  number  = {9},
  pages   = {1659--1671},
  year    = {1997},
  doi     = {10.1016/S0893-6080(97)00011-7}
}

@article{MaassMarkram2004,
  author  = {Maass, Wolfgang and Markram, Henry},
  title   = {On the Computational Power of Circuits of Spiking Neurons},
  journal = {Journal of Computer and System Sciences},
  volume  = {69},
  number  = {4},
  pages   = {593--616},
  year    = {2004},
  doi     = {10.1016/j.jcss.2004.04.001}
}

@article{Mostafa2018Temporal,
  author  = {Mostafa, Hesham},
  title   = {Supervised Learning Based on Temporal Coding in Spiking Neural Networks},
  journal = {IEEE Transactions on Neural Networks and Learning Systems},
  volume  = {29},
  number  = {7},
  pages   = {3227--3235},
  year    = {2018},
  doi     = {10.1109/TNNLS.2017.2726060}
}

@article{Comsa2022Temporal,
  author  = {Comsa, Iulia-Maria and Potempa, Krzysztof and Versari, Luca and Fischbacher, Thomas and Gesmundo, Andrea and Alakuijala, Jyrki},
  title   = {Temporal Coding in Spiking Neural Networks With Alpha Synaptic Function: Learning With Backpropagation},
  journal = {IEEE Transactions on Neural Networks and Learning Systems},
  volume  = {33},
  number  = {10},
  pages   = {5939--5952},
  year    = {2022},
  doi     = {10.1109/TNNLS.2021.3071976}
}

@article{Stockl2021TwoSpikes,
  author  = {St{\"o}ckl, Christoph and Maass, Wolfgang},
  title   = {Optimized Spiking Neurons Can Classify Images with High Accuracy through Temporal Coding with Two Spikes},
  journal = {Nature Machine Intelligence},
  volume  = {3},
  number  = {3},
  pages   = {230--238},
  year    = {2021},
  doi     = {10.1038/s42256-021-00311-4}
}

@article{Nguyen2025TimeToSpike,
  author  = {Nguyen, Duc Anh and Araya, Ernesto and Fono, Adalbert and Kutyniok, Gitta},
  title   = {Time to Spike? Understanding the Representational Power of Spiking Neural Networks in Discrete Time},
  journal = {arXiv preprint arXiv:2505.18023},
  year    = {2025},
  doi     = {10.48550/arXiv.2505.18023},
  url     = {https://arxiv.org/abs/2505.18023}
}

@article{Guo2026EffectiveDimension,
  author  = {Guo, Dongxin and Wu, Jikun and Yiu, Siu Ming},
  title   = {Closing the Theory--Practice Gap in Spiking Transformers via Effective Dimension},
  journal = {arXiv preprint arXiv:2604.15769},
  year    = {2026},
  doi     = {10.48550/arXiv.2604.15769},
  url     = {https://arxiv.org/abs/2604.15769}
}

@article{Tavanaei2019DeepSNN,
  author  = {Tavanaei, Amirhossein and Ghodrati, Masoud and Kheradpisheh, Saeed Reza and Masquelier, Timoth{\'e}e and Maida, Anthony},
  title   = {Deep Learning in Spiking Neural Networks},
  journal = {Neural Networks},
  volume  = {111},
  pages   = {47--63},
  year    = {2019},
  doi     = {10.1016/j.neunet.2018.12.002}
}

@article{Roy2019Neuromorphic,
  author  = {Roy, Kaushik and Jaiswal, Akhilesh and Panda, Priyadarshini},
  title   = {Towards Spike-Based Machine Intelligence with Neuromorphic Computing},
  journal = {Nature},
  volume  = {575},
  pages   = {607--617},
  year    = {2019},
  doi     = {10.1038/s41586-019-1677-2}
}

@article{Rueckauer2017Conversion,
  author  = {Rueckauer, Bodo and Lungu, Iulia-Alexandra and Hu, Yuhuang and Pfeiffer, Michael and Liu, Shih-Chii},
  title   = {Conversion of Continuous-Valued Deep Networks to Efficient Event-Driven Networks for Image Classification},
  journal = {Frontiers in Neuroscience},
  volume  = {11},
  pages   = {682},
  year    = {2017},
  doi     = {10.3389/fnins.2017.00682}
}

@article{Eshraghian2023Lessons,
  author  = {Eshraghian, Jason K. and Ward, Max and Neftci, Emre O. and Wang, Xinxin and Lenz, Gregor and Dwivedi, Girish and Bennamoun, Mohammed and Jeong, Doo Seok and Lu, Wei D.},
  title   = {Training Spiking Neural Networks Using Lessons from Deep Learning},
  journal = {Proceedings of the IEEE},
  volume  = {111},
  number  = {9},
  pages   = {1016--1054},
  year    = {2023},
  doi     = {10.1109/JPROC.2023.3308088}
}

@inproceedings{Zhou2023Spikformer,
  author    = {Zhou, Zhaokun and Zhu, Yuesheng and He, Chao and Wang, Yaowei and Yan, Shuicheng and Tian, Yonghong and Yuan, Li},
  title     = {Spikformer: When Spiking Neural Network Meets Transformer},
  booktitle = {International Conference on Learning Representations},
  year      = {2023},
  url       = {https://openreview.net/forum?id=frE4fUwz_h}
}

@article{Zhou2023Spikingformer,
  author  = {Zhou, Chenlin and Yu, Liutao and Zhou, Zhaokun and Zhang, Han and Wang, Jiaqi and Zhou, Huihui and Ma, Zhengyu and Tian, Yonghong},
  title   = {Spikingformer: A Key Foundation Model for Spiking Neural Networks},
  journal = {Proceedings of the AAAI Conference on Artificial Intelligence},
  volume  = {40},
  number  = {3},
  pages   = {2236--2244},
  year    = {2026},
  doi     = {10.1609/aaai.v40i3.37207},
  url     = {https://ojs.aaai.org/index.php/AAAI/article/view/37207}
}

@inproceedings{Yao2023SDT,
  author    = {Yao, Man and Hu, Jiakui and Zhou, Zhaokun and Yuan, Li and Tian, Yonghong and Xu, Bo and Li, Guoqi},
  title     = {Spike-Driven Transformer},
  booktitle = {Advances in Neural Information Processing Systems},
  volume    = {36},
  year      = {2023},
  doi       = {10.52202/075280-2798}
}

@inproceedings{Yao2024SDTV2,
  author    = {Yao, Man and Hu, Jiakui and Hu, Tianxiang and Xu, Yifan and Zhou, Zhaokun and Tian, Yonghong and Xu, Bo and Li, Guoqi},
  title     = {Spike-Driven Transformer V2: Meta Spiking Neural Network Architecture Inspiring the Design of Next-Generation Neuromorphic Chips},
  booktitle = {International Conference on Learning Representations},
  year      = {2024},
}

@inproceedings{Shi2024SpikingResformer,
  author    = {Shi, Xinyu and Hao, Zecheng and Yu, Zhaofei},
  title     = {SpikingResformer: Bridging ResNet and Vision Transformer in Spiking Neural Networks},
  booktitle = {Proceedings of the IEEE/CVF Conference on Computer Vision and Pattern Recognition},
  pages     = {5610--5619},
  year      = {2024},
  doi       = {10.1109/CVPR52733.2024.00536}
}

@inproceedings{Zhou2024QKFormer,
  author    = {Zhou, Chenlin and Zhang, Han and Zhou, Zhaokun and Yu, Liutao and Huang, Liwei and Fan, Xiaopeng and Yuan, Li and Ma, Zhengyu and Zhou, Huihui and Tian, Yonghong},
  title     = {{QKFormer}: Hierarchical Spiking Transformer Using {Q--K} Attention},
  booktitle = {Advances in Neural Information Processing Systems},
  volume    = {37},
  year      = {2024},
  doi       = {10.52202/079017-0416}
}

@inproceedings{Zhou2024SEMM,
  author    = {Zhou, Zhaokun and Lu, Yijie and Jia, Yanhao and Che, Kaiwei and Niu, Jun and Huang, Liwei and Shi, Xinyu and Zhu, Yuesheng and Li, Guoqi and Yu, Zhaofei and Yuan, Li},
  title     = {Spiking Transformer with Experts Mixture},
  booktitle = {Advances in Neural Information Processing Systems},
  volume    = {37},
  year      = {2024},
  doi       = {10.52202/079017-0322}
}

@article{Yao2025SDTV3,
  author  = {Yao, Man and Qiu, Xuerui and Hu, Tianxiang and Hu, Jiakui and Chou, Yuhong and Tian, Keyu and Liao, Jianxing and Leng, Luziwei and Xu, Bo and Li, Guoqi},
  title   = {Scaling Spike-Driven Transformer with Efficient Spike Firing Approximation Training},
  journal = {IEEE Transactions on Pattern Analysis and Machine Intelligence},
  volume  = {47},
  number  = {4},
  pages   = {2973--2990},
  year    = {2025},
  doi     = {10.1109/TPAMI.2025.3530246}
}

@inproceedings{Vaswani2017Attention,
  author    = {Vaswani, Ashish and Shazeer, Noam and Parmar, Niki and Uszkoreit, Jakob and Jones, Llion and Gomez, Aidan N. and Kaiser, Lukasz and Polosukhin, Illia},
  title     = {Attention Is All You Need},
  booktitle = {Advances in Neural Information Processing Systems},
  volume    = {30},
  year      = {2017},
  url       = {https://papers.nips.cc/paper_files/paper/2017/hash/3f5ee243547dee91fbd053c1c4a845aa-Abstract.html}
}

@article{Shazeer2020GLUVariants,
  author        = {Shazeer, Noam},
  title         = {{GLU} Variants Improve Transformer},
  journal       = {arXiv preprint arXiv:2002.05202},
  year          = {2020},
  doi           = {10.48550/arXiv.2002.05202},
  url           = {https://arxiv.org/abs/2002.05202}
}

@inproceedings{KingmaBa2015Adam,
  author    = {Kingma, Diederik P. and Ba, Jimmy},
  title     = {Adam: A Method for Stochastic Optimization},
  booktitle = {International Conference on Learning Representations},
  year      = {2015},
  url       = {https://arxiv.org/abs/1412.6980}
}

@inproceedings{Deng2009ImageNet,
  author    = {Deng, Jia and Dong, Wei and Socher, Richard and Li, Li-Jia and Li, Kai and Fei-Fei, Li},
  title     = {{ImageNet}: A Large-Scale Hierarchical Image Database},
  booktitle = {2009 IEEE Conference on Computer Vision and Pattern Recognition},
  pages     = {248--255},
  year      = {2009},
  doi       = {10.1109/CVPR.2009.5206848}
}

\newpage
\appendix
\section*{Appendix Contents and Notation}
\phantomsection
\addcontentsline{toc}{section}{Appendix Contents and Notation}

\paragraph{Appendix contents.}
Appendix~\ref{app:complete-proofs} gives the definitions, inherited geometric
ingredients, product-quotient results, and compositional capacity proofs.
Appendices~\ref{app:b1}--\ref{app:b4} quantify state-exposure corrections,
finite-alphabet recovery, budget crossover, and finite-model tightness.
Appendix~\ref{app:b5} gives static diagnostics under architecture profiles,
and Appendix~\ref{app:b6} reports recovery in trained models and its controls.

\paragraph{Notation.}
\begin{center}
\small
\begin{tabular}{@{}p{0.24\textwidth}p{0.69\textwidth}@{}}
\toprule
Symbol & Meaning \\
\midrule
\(\mathcal A,\phi,\psi\) & Architecture, front-end parameters, and downstream parameters. \\
\(\mathcal P_\phi,m_\phi,m\) & Front-end atom partition, its cardinality, and a uniform atom budget with \(m_\phi\le m\). \\
\(s,L,H\) & Token count, number of layers, and number of attention heads. \\
\(T_b,d_b,n_b\) & Latency, width, and input dimension of branch \(b\). \\
\(\pi,\Gamma_{\phi,\psi}\) & Finite observation and atom-level combination signature. \\
\(\operatorname{TraceComb},\operatorname{OutComb}\) & Retained-trace and final-output combination capacities. \\
\(\Sigma(a_b),Q_b^{\rm nom},q_b^{\rm glob}\) & Scalar decoder image, nominal decoded-grid size, and realizable global branch-alphabet size. \\
\(B_b^{\rm glob},\widehat B_b\) & Exact global simultaneous-exposure cap and its geometric closed-form relaxation. \\
\(\Nfrak(N;Q,B)\) & Number of length-\(N\) assignments using at most \(B\) of \(Q\) labels. \\
\(c_{h,\ell}^{(r)}\) & Product-quotient size for head \(h\), layer \(\ell\), and recovery rule \(r\). \\
\(L_{QK},L_S\) & Branch-assignment and score-assignment budgets. \\
\(\Dreal,\Dcap\) & Number of realizable score-quotient assignments on the declared slots and its certified cap. \\
\(K_{\mathrm{Attn}},K_{\mathrm{FFN}},K_{\mathrm{Block}}\) & Attention, feed-forward, and block capacity factors. \\
\bottomrule
\end{tabular}
\end{center}


\section{Complete Proofs for the Architecture-Level Capacity Bounds}
\label{app:complete-proofs}

This appendix gives the complete arguments underlying
Section~\ref{sec:main}. A front-end realization is fixed before
downstream parameters vary, and Theorems~\ref{thm:trace}--\ref{thm:network}
retain the post-interaction finite trace rather than the pre-product
operands.

\subsection{Notation and Region-Combination Capacity}
\label{app:notation-capacity}

Fix an SNN-Transformer architecture $\mathcal A$, including its layers,
heads, widths, latencies, temporal decoders, recovery rules, residual
paths, and finite spike-state interfaces.  Write a parameter realization
as $\theta=(\phi,\psi)$, where $\phi\in\Theta_{\mathrm{front}}$
determines the front-end atomization and
$\psi\in\Theta_{\mathrm{down}}(\phi)$ contains the downstream
parameters.  Thus
\[
\mathcal F_{\mathcal A}
=\{F_{\phi,\psi}:\phi\in\Theta_{\mathrm{front}},\
\psi\in\Theta_{\mathrm{down}}(\phi)\}.
\]
Training is not part of the capacity definition: it selects one member
of this class and cannot enlarge the architecture-level envelope.

For a fixed deterministic map $F:\Omega\to\mathbb R^p$, define
\[
U_F:=F(\Omega),\qquad M_F:=|U_F|,
\qquad C_F(u):=\{x\in\Omega:F(x)=u\}\quad(u\in U_F).
\]
All cardinalities below are finite.

\apxstatement{apxdefinition}{def:apx-base-atoms}{Definition}{Base atoms}
For a fixed front-end realization $\phi$, let
\[
\mathcal P_\phi=\{R_1^\phi,\ldots,R_{m_\phi}^\phi\}
\]
be its finite constant-state partition.  Each atom is a region on which
the selected front-end branches expose the same discrete spike state or
decoded finite state to the downstream modules. For a sequence of length
$s$, this is the joint state of all $s$ token positions.

\apxstatement{apxdefinition}{def:apx-observation}{Definition}{Finite observation or quotient}
For a module with finite state space $\mathcal S$, let
$\pi:\mathcal S\to\mathcal Y$ be the finite observation used for
counting.  If a module contains a real-valued deterministic
computation, $\pi$ denotes its induced finite spike code, finite
quotient class, or explicitly specified combinatorial signature, not
the unrestricted real value.

\apxstatement{apxdefinition}{def:apx-signature}{Definition}{Combination signature}
Conditional on $\phi$, the atom-level signature of a downstream
realization $\psi$ is
\[
\Gamma_{\phi,\psi}(\mathcal P_\phi)
:=\bigl(\pi(F_{\phi,\psi}(R_1^\phi)),\ldots,
\pi(F_{\phi,\psi}(R_{m_\phi}^\phi))\bigr)
\in\mathcal Y^{m_\phi}.
\]

\apxstatement{apxdefinition}{def:apx-trace-comb}{Definition}{Architecture-level region-combination capacity}
Define
\begin{align*}
\mathrm{Comb}_{\mathcal P_\phi}(\mathcal A;\pi)
&:=\left|\left\{\Gamma_{\phi,\psi}(\mathcal P_\phi):
\psi\in\Theta_{\mathrm{down}}(\phi)\right\}\right|,\\
\mathrm{Comb}_{m}(\mathcal A;\pi)
&:=\sup_{\substack{\phi\in\Theta_{\mathrm{front}}:\\
|\mathcal P_\phi|\le m}}
\mathrm{Comb}_{\mathcal P_\phi}(\mathcal A;\pi).
\end{align*}
For the retained interaction-trace observation used in
Section~\ref{sec:main}, we write
$\operatorname{TraceComb}_m(\mathcal A;\pi)
:=\operatorname{Comb}_m(\mathcal A;\pi)$.
\apxstatement{apxassumption}{ass:apx-interface}{Assumption}{Post-alphabet deterministic processing}
Every map applied after a finite realized alphabet, including affine
maps, normalization, activations, softmax, residual projections, and
MLP blocks, is deterministic in its stated finite inputs and explicit
side states.

\apxstatement{apxlemma}{lem:apx-alphabet}{Lemma}{Alphabet monotonicity for a fixed parameter}
Let $F:\Omega\to\mathbb R^m$ have finite alphabet $U_F$, and let
$G:\mathbb R^m\to\mathbb R^p$ be deterministic.  Then
\[
U_{G\circ F}=G(U_F),\qquad
M_{G\circ F}=|G(U_F)|\le |U_F|=M_F.
\]
With $u\sim_Gu'$ iff $G(u)=G(u')$,
$M_{G\circ F}=|U_F/\!\sim_G|$, with equality to $|U_F|$ exactly when
$G|_{U_F}$ is injective.  Moreover, for $y\in G(U_F)$,
\[
C_{G\circ F}(y)=\bigcup_{\substack{u\in U_F\\G(u)=y}}C_F(u).
\]

\emph{Proof.}
By definition, every element of $U_{G\circ F}$ is $G(u)$ for some
$u\in U_F$, so $U_{G\circ F}\subseteq G(U_F)$.  Conversely, if
$y=G(u)$ with $u\in U_F=F(\Omega)$, then $u=F(x)$ for some $x$ and
$y=G(F(x))\in U_{G\circ F}$.  Hence the two sets coincide and a
deterministic map cannot increase their cardinality.  The equivalence
classes are precisely the nonempty fibers of $G|_{U_F}$; all fibers are
singletons exactly when this restriction is injective.  Finally,
$G(F(x))=y$ iff $F(x)$ belongs to one of the displayed fibers, proving
the union formula. \hfill$\square$

This lemma concerns one fixed parameter realization.  It is distinct
from the number of atom labelings realizable as downstream parameters
vary.

\subsection{Spike-Recovered Branch Budgets}
\label{app:branch-proofs}

\noindent\textbf{Role of the geometric ingredients.}
The single-neuron Time-to-Spike result recalled below is due to
\citet{Nguyen2025TimeToSpike}. We include the geometric ingredients to make the
branch-budget instantiation self-contained. They provide bounds on the finite
states exposed by a branch; the subsequent assignment analysis uses these
bounds to study shared-slot labelings and Transformer interactions.

Let the latency be $T$ and define
\[
[T]:=\{1,\ldots,T\},\qquad
\kappa_T:=\frac{T(T+1)}2,\qquad
\rho_T:=1+\kappa_T=\frac{T^2+T+2}{2}.
\]
For $S=(s(t))_{t=1}^T\in\{0,1\}^{d\times T}$ and a fixed temporal
decoder $a=(a_1,\ldots,a_T)^\top$, write
\[
Sa:=\left(\sum_{t=1}^T a_tS_{1t},\ldots,
\sum_{t=1}^T a_tS_{dt}\right)^\top,
\quad
\Sigma(a):=\left\{\sum_{t=1}^Ta_t\epsilon_t:
\epsilon_t\in\{0,1\}\right\},
\quad \sigma(a):=|\Sigma(a)|.
\]

\apxstatement{apxlemma}{lem:apx-lif-regions}{Lemma}{Recalled Time-to-Spike separation; \citet{Nguyen2025TimeToSpike}}
For the constant-drive, soft-reset LIF model in Equation~\ref{eq:lif}
with leakage $\beta\in(0,1]$, one neuron observed for $T$ steps partitions
input space by parallel
hyperplanes into at most
\[
\rho_T=1+\frac{T(T+1)}2
\]
regions, and this bound is attainable.

\emph{Proof.}
Write $z(x)=\langle w,x\rangle+b$.  The dynamics are
\[
s(t)=H(\beta u(t-1)+z(x)-\vartheta),\qquad
u(t)=\beta u(t-1)+z(x)-\vartheta s(t).
\]
Expanding the membrane state gives
\[
u(t-1)=\beta^{t-1}u(0)+\sum_{i=0}^{t-2}\beta^iz(x)
-\vartheta\sum_{i=0}^{t-2}\beta^is(t-1-i).
\]
Because $\sum_{i=0}^{t-1}\beta^i>0$, the decision at step $t$ can be
written
\[
s(t)=H\!\left(z(x)-g_{t-1}(s(1),\ldots,s(t-1))\right),
\]
where
\[
g_{t-1}(a_1,\ldots,a_{t-1})
=\frac{-\beta^tu(0)+\vartheta\left(1+
\sum_{i=1}^{t-1}\beta^ia_{t-i}\right)}
{\sum_{i=0}^{t-1}\beta^i}.
\]
Every candidate boundary therefore has normal $w$.  A boundary indexed
by a past history can add a region only inside the interval that
realizes that history.  Group the histories by their previous spike
count $r=\sum_{j=1}^{t-1}a_j$.  For fixed $r$, the history intervals
and candidate thresholds are oppositely ordered, so at most one
candidate contributes.  Since $r\in\{0,\ldots,t-1\}$, step $t$ adds at
most $t$ regions.  Consequently
\[
N(T)\le 1+\sum_{t=1}^Tt=1+\frac{T(T+1)}2.
\]
For tightness, take $\beta=\vartheta=1$ and
$u(0)=\alpha\in(0,1)\setminus\mathbb Q$.  The thresholds
$(r+1-\alpha)/t$ lie in the corresponding previous-count intervals and
are noncoincident across time, so every step adds exactly $t$ regions.
\hfill$\square$

\apxstatement{apxdefinition}{def:apx-geometric-budget}{Definition}{Time-to-Spike geometric budget}
For input dimension $n$, decoded width $d$, and latency $T$, define
\[
R(n,d,T):=
\begin{cases}
\displaystyle\sum_{i=0}^{n}\binom di\kappa_T^i,&d\ge n,\\[4pt]
\rho_T^d,&d<n.
\end{cases}
\]
This is the parallel-family arrangement bound: $d$ neurons induce $d$
parallel families with at most $\kappa_T$ effective cuts each.

\apxstatement{apxlemma}{lem:apx-region-attainment}{Lemma}{Attainability of the parallel-family budget}
Before temporal decoding, there are $d$-neuron LIF branches whose joint
spike histories induce exactly $R(n,d,T)$ constant regions.

\emph{Proof.}
Use the tight single-neuron parameters from
Lemma~\ref{lem:apx-lif-regions}, for which each
neuron supplies $\kappa_T$ distinct effective boundaries and a distinct
history on every interval. Choose the $d$ neuron normals in general
position, so every subset of at most $n$ normals is linearly independent,
and choose their affine scales and offsets generically. The exceptional
choices that create a coincident boundary or an intersection of more
than $n$ families form a finite union of proper algebraic sets, so they
can be avoided. Adding the $j$th family of $\kappa_T$ parallel
hyperplanes then obeys the arrangement recurrence
\[
A(j,n)=A(j-1,n)+\kappa_T A(j-1,n-1),
\qquad A(0,n)=A(j,0)=1.
\]
Hence
$A(d,n)=\sum_{i=0}^{\min\{d,n\}}\binom di\kappa_T^i$, which equals
$R(n,d,T)$ in both cases of Definition~\ref{def:apx-geometric-budget}.
Crossing any effective
boundary changes that neuron's history, so the joint spike history is
constant on, and distinguishes, every arrangement cell. A
history-injective temporal decoder preserves the same count.
\hfill$\square$

\apxstatement{apxlemma}{lem:apx-decoder-quotient}{Lemma}{Temporal decoder quotient}
Let $\mathcal S\subseteq\{0,1\}^{d\times T}$ be finite and define
$\Lambda_a(S)=Sa$.  On $\mathcal S$, set $S\sim_aS'$ iff
$Sa=S'a$.  Then
\[
|\Lambda_a(\mathcal S)|=|\mathcal S/\!\sim_a|
\le\min\{|\mathcal S|,\sigma(a)^d\}.
\]
For any fixed $h\in\mathbb R^d$, the shifted decoder
$D_h(S)=Sa+h$ induces the same quotient.

\emph{Proof.}
The classes of $\sim_a$ are the fibers of $\Lambda_a$.  Each decoded
coordinate belongs to $\Sigma(a)$, so the image is contained in
$\Sigma(a)^d$ and has size at most $\sigma(a)^d$ and
$|\mathcal S|$.  Finally, $Sa+h=S'a+h$ iff $Sa=S'a$. \hfill$\square$

\noindent\textbf{Full-count interfaces and temporal conventions.}
The temporal decoder specifies which finite information is retained at the
analyzed interface. The general results use $\sigma(a)$ explicitly. The
count-decoded specialization retains all $T+1$ count levels, without imposing
a further binary decision or another deterministic coarsening of those counts.
In this sense it is the full count-retaining interface within the count-based
comparison family.

More generally, consider the same architecture family with fixed observations
$\pi_{\mathrm{fine}}$ and $\pi_{\mathrm{coarse}}$. If a fixed map $g$,
independent of the varied parameters, satisfies
$\pi_{\mathrm{coarse}}=g\circ\pi_{\mathrm{fine}}$, every coarse region
assignment is an image of a fine assignment. Hence
\[
\operatorname{TraceComb}_m(\mathcal A;\pi_{\mathrm{coarse}})
\leq
\operatorname{TraceComb}_m(\mathcal A;\pi_{\mathrm{fine}}).
\]
This comparison concerns a declared interface and its fixed coarsenings.
Timing-dependent observations that distinguish histories with the same count
require the corresponding retained temporal states. They are not identified
with count decoding merely because their implementations also use spikes.

\apxstatement{apxproposition}{prop:apx-branch-budget}{Proposition}{Decoded branch budget}
For a constant-drive LIF branch $b$ obeying Equation~\ref{eq:lif}, with
input dimension $n_b$, decoded dimension $d_b$,
latency $T_b$, fixed decoder $a_b$, admissible parameters $\eta$, and
decoded image $U_b(\eta)$, define
\begin{align*}
Q_b^{\mathrm{nom}}&:=\sigma(a_b)^{d_b},&
U_b^{\mathrm{glob}}&:=\bigcup_\eta U_b(\eta),&
q_b^{\mathrm{glob}}&:=|U_b^{\mathrm{glob}}|,\\
B_b^{\mathrm{glob}}&:=\sup_\eta|U_b(\eta)|,&
\widehat B_b&:=\min\{R(n_b,d_b,T_b),Q_b^{\mathrm{nom}}\}.
\end{align*}
Then $q_b^{\mathrm{glob}}\le Q_b^{\mathrm{nom}}$ and every realization
satisfies
\[
|U_b(\eta)|\le B_b^{\mathrm{glob}}
\le\min\{R(n_b,d_b,T_b),q_b^{\mathrm{glob}}\}
\le\widehat B_b.
\]

\emph{Proof.}
The union $U_b^{\mathrm{glob}}$ is contained in the nominal decoder
grid $\Sigma(a_b)^{d_b}$, proving the first inequality.
Lemma~\ref{lem:apx-lif-regions} and the
parallel-family arrangement bound give at most $R(n_b,d_b,T_b)$ spike
patterns to one realization, while membership in the global union gives
the independent cap $q_b^{\mathrm{glob}}$. Taking the supremum over
$\eta$ and then relaxing $q_b^{\mathrm{glob}}$ to
$Q_b^{\mathrm{nom}}$ proves the chain. \hfill$\square$

\apxstatement{apxdefinition}{def:apx-image-count}{Definition}{Image-capped assignment count}
For a global alphabet of size $Q$, an image cap $B\le Q$, and $N$
labeled slots, define
\[
\Nfrak(N;Q,B):=
\sum_{j=1}^{\min\{N,B\}}\binom Qj j!\,S(N,j).
\]
Equivalently, this is the number of maps $\tau:[N]\to[Q]$ satisfying
$|\operatorname{Im}(\tau)|\le B$.  Indeed, condition on image size
$j$: choose the labels, partition the slots into $j$ nonempty fibers,
and biject those fibers with the chosen labels. Thus a branch admits
the tighter count
$\Nfrak(N;q_b^{\mathrm{glob}},B_b^{\mathrm{glob}})$ when its realizable
union is known. Otherwise, replacing that union by the nominal decoder
grid gives the certified closed-form envelope
$\Nfrak(N;Q_b^{\mathrm{nom}},\widehat B_b)$.

\noindent\textbf{What the image-capped count measures.}
The quantity $\Nfrak(N;Q,B)$ exactly counts the class of all maps from $N$
labeled slots to a $Q$-symbol alphabet whose images contain at most $B$
labels. The realizable labeling set of a particular parameterized branch is a
subset of this class. Its additional geometric restrictions may reduce the
realized count without changing the image-capped identity.
Proposition~\ref{prop:branch} isolates the simultaneous-exposure restriction
so that the same assignment argument can be composed across different branches
and interactions.

\apxstatement{apxcorollary}{cor:apx-image-growth}{Corollary}{Per-atom growth rate}
For fixed integers $Q\ge B\ge1$,
\[
\lim_{N\to\infty}\frac{1}{N}\log\Nfrak(N;Q,B)=\log B.
\]

\emph{Proof.}
For fixed $j$, inclusion--exclusion gives
$j!S(N,j)=j^N+O((j-1)^N)$. Hence the summand with $j=B$ is
$\binom QB B^N(1+o(1))$, while every summand with $j<B$ is
$O((B-1)^N)$. Taking logarithms and dividing by $N$ proves the claim.
\hfill$\square$

\subsection{Multiplicative Quotients}
\label{app:multiplicative-proofs}

\noindent\textbf{Counting convention.}
The decoder, recovery rule, and recovery parameters are fixed within each
capacity count. Product classes are defined by exact equality on the prescribed
finite alphabets. A real-valued score therefore names an element of a finite
product image; it is not an additional freely varying state in the counted
alphabet. Recovery changes which existing operand pairs collide.

A prescribed fixed quantizer applied to this local product interface defines a
further quotient. The exact distinguishability results do not assert a uniform
storage-bit or noise-margin guarantee, and no such guarantee is needed for the
finite-alphabet capacity defined here.

Let $U_q,U_k\subseteq\mathbb R^d$ be finite decoded core-value sets,
$M_q=|U_q|$, $M_k=|U_k|$, and $\mathcal P=U_q\times U_k$.
Here ``generic'' means outside a finite union of proper affine
subspaces of the relevant parameter space.  For integer zero-points,
generic integer choices exist because finitely many proper affine lines
cannot cover $\mathbb Z^2$.

\subsubsection{Dot-product channel}

Use the three recovery maps, with $z\in\mathbb R$ and
$c\in\mathbb R^d$ at theorem level,
\[
D_{\mathrm{raw}}(S)=Sa,\qquad
D_{\mathrm{zp}}(S)=Sa-z\mathbf1_d,\qquad
D_c(S)=Sa+c.
\]

\apxstatement{apxtheorem}{thm:apx-dot-quotient}{Theorem}{Dot-product quotient}
For the scalar channel $q^\top k$, define
\begin{align*}
C_{\max}^{(0)}
&:=|\{u^\top v:u\in U_q,v\in U_k\}|,\\
C_{\max}^{(z)}
&:=|\{(u^\top v,\mathbf1_d^\top u,\mathbf1_d^\top v):
u\in U_q,v\in U_k\}|,\\
C_{\max}^{(c)}&:=M_qM_k.
\end{align*}
For fixed zero-points or shifts, the realized alphabet sizes are at
most the corresponding quantities.  Generic integer scalar
zero-points and generic real-valued vector shifts attain the latter two bounds,
and
\[
C_{\max}^{(0)}\le C_{\max}^{(z)}\le C_{\max}^{(c)}=M_qM_k.
\]

\emph{Proof.}
Without shifts, two pairs collide exactly when their dot products
agree, giving $C_{\max}^{(0)}$.  For scalar zero-points,
\[
(u-z_q\mathbf1_d)^\top(v-z_k\mathbf1_d)
=u^\top v-z_k\mathbf1_d^\top u-z_q\mathbf1_d^\top v+dz_qz_k.
\]
The final term is pair-independent.  Pairs with the same invariant
triple collide for all $(z_q,z_k)$.  If their triples differ, equality
imposes one nontrivial affine equation in $(z_q,z_k)$.  Avoiding the
finite collection of bad lines separates all distinct triples.

For real-valued vector shifts,
\[
(u+c_q)^\top(v+c_k)=u^\top v+c_q^\top v+c_k^\top u+c_q^\top c_k.
\]
For two distinct pairs, equality defines a proper affine hyperplane in
$\mathbb R^d\times\mathbb R^d$.  Generic shifts avoid the finite union
of these hyperplanes and separate all $M_qM_k$ pairs.  Nongeneric
choices can only reduce the image.  Finally, projection of the
zero-point invariant triple onto $u^\top v$ maps its image onto the raw
image, and every triple is generated by a pair in $\mathcal P$, proving
the hierarchy. \hfill$\square$

\apxstatement{apxcorollary}{cor:apx-dot-count}{Corollary}{Count-decoder bottleneck for dot products}
Assume $a_t=1$ and $U_q,U_k\subseteq\{0,\ldots,T\}^d$.  Then
\[
C_{\max}^{(0)}\le dT^2+1,\qquad
C_{\max}^{(z)}\le
\min\{M_qM_k,(dT^2+1)(dT+1)^2\},\qquad
C_{\max}^{(c)}=M_qM_k.
\]
If $U_q=U_k=\{0,\ldots,T\}^d$, then
$M_q=M_k=(T+1)^d$, $C_{\max}^{(c)}=(T+1)^{2d}$, while
$C_{\max}^{(0)}\le dT^2+1$.

\emph{Proof.}
Each coordinate is in $\{0,\ldots,T\}$, so the integer dot product is
in $\{0,\ldots,dT^2\}$.  The zero-point invariant triple has one
coordinate with at most $dT^2+1$ values and two with at most $dT+1$
values, and it also cannot exceed $M_qM_k$.  The vector-shift result is
Theorem~\ref{thm:apx-dot-quotient}. \hfill$\square$

\apxstatement{apxcorollary}{cor:apx-dot-silent}{Corollary}{Silent-query bottleneck for dot products}
Assume count decoding, let $u=0$ be realized, and take
$U_k\subseteq\{0,\ldots,T\}^d$.  A silent row distinguishes one key
logit under raw recovery, at most $dT+1$ under scalar zero-point
recovery, and $|U_k|$ under generic vector-shift recovery.

\emph{Proof.}
The raw score is identically zero.  Under scalar zero-points,
\[
(-z_q\mathbf1_d)^\top(v-z_k\mathbf1_d)
=-z_q\mathbf1_d^\top v+dz_qz_k,
\]
which depends only on the total count
$\mathbf1_d^\top v\in\{0,\ldots,dT\}$.  For vector shift $c_q$, two keys
$v\ne v'$ collide only if $c_q^\top(v-v')=0$, a proper hyperplane
condition.  A generic $c_q$ avoids all finitely many such hyperplanes.
\hfill$\square$

\apxstatement{apxcorollary}{cor:apx-dot-tied}{Corollary}{Tied QK symmetry bottleneck}
If $U_q=U_k=U=\{u_1,\ldots,u_M\}$ and query/key shifts are tied, then
the score table is symmetric and
\[
C_{\mathrm{tied}}\le\frac{M(M+1)}2.
\]
Under raw count decoding,
\[
C_{\mathrm{tied}}^{(0)}
\le\min\left\{\frac{M(M+1)}2,dT^2+1\right\}.
\]

\emph{Proof.}
Every tied score has the form $\widetilde u_i^\top\widetilde u_j$ and
therefore equals its transpose.  Ordered pairs reduce to unordered
pairs with repetition; Corollary~\ref{cor:apx-dot-count} supplies the count
refinement.
\hfill$\square$

\subsubsection{Hadamard channel}

For $u,v\in\mathbb R^d$, write
$u\odot v=(u_1v_1,\ldots,u_dv_d)$.

\apxstatement{apxtheorem}{thm:apx-hadamard-quotient}{Theorem}{Hadamard-product quotient}
Define
\[
C_{\odot,\max}^{(0)}:=
|\{u\odot v:u\in U_q,v\in U_k\}|,\qquad
C_{\odot,\max}^{(z)}=C_{\odot,\max}^{(c)}:=M_qM_k.
\]
Generic scalar integer zero-points and generic real-valued vector shifts attain
the latter two capacities, so
\[
C_{\odot,\max}^{(0)}
\le C_{\odot,\max}^{(z)}=C_{\odot,\max}^{(c)}=M_qM_k.
\]

\emph{Proof.}
The raw result is the image of $(u,v)\mapsto u\odot v$.  For scalar
zero-points,
\[
(u-z_q\mathbf1_d)\odot(v-z_k\mathbf1_d)
=u\odot v-z_qv-z_ku+z_qz_k\mathbf1_d.
\]
For distinct pairs, choose a coordinate $r$ on which
$(u_r,v_r)\ne(u_r',v_r')$.  Equality in that coordinate implies
\[
u_rv_r-u_r'v_r'-z_q(v_r-v_r')-z_k(u_r-u_r')=0,
\]
a nontrivial affine condition.  Avoiding the finite union of bad sets
separates all pairs.  The vector-shift identity
\[
(u+c_q)\odot(v+c_k)
=u\odot v+c_q\odot v+c_k\odot u+c_q\odot c_k
\]
gives the same finite-hyperplane argument. \hfill$\square$

\apxstatement{apxcorollary}{cor:apx-hadamard-count}{Corollary}{Count-decoder bottleneck for Hadamard products}
For $U_q,U_k\subseteq\{0,\ldots,T\}^d$, define
\[
\Pi_T:=\{ij:0\le i,j\le T,\ i,j\in\mathbb Z\},
\qquad \mu_T:=|\Pi_T|.
\]
Then
\[
C_{\odot,\max}^{(0)}\le\mu_T^d\le(T^2+1)^d,
\qquad
C_{\odot,\max}^{(z)}=C_{\odot,\max}^{(c)}=M_qM_k
\]
for generic shifts.  If the full count alphabet is realized, the raw
image has size exactly $\mu_T^d$ and the shifted capacities are
$(T+1)^{2d}$.

\emph{Proof.}
Each coordinate of $u\odot v$ belongs to $\Pi_T$, so the raw image lies
in $\Pi_T^d$.  Under the full count alphabet, coordinates vary
independently and attain every point of $\Pi_T^d$.  The shifted claims
follow from Theorem~\ref{thm:apx-hadamard-quotient}. \hfill$\square$

\apxstatement{apxcorollary}{cor:apx-hadamard-silent}{Corollary}{Silent-query bottleneck is removed by Hadamard recovery}
If $u=0$ is realized, the raw Hadamard row has one output.  Under scalar
zero-point recovery with $z_q\ne0$,
\[
|\{(-z_q\mathbf1_d)\odot(v-z_k\mathbf1_d):v\in U_k\}|=|U_k|,
\]
and under vector-shift recovery with every coordinate of $c_q$ nonzero,
\[
|\{c_q\odot(v+c_k):v\in U_k\}|=|U_k|.
\]

\emph{Proof.}
The raw output is zero.  The scalar expression is
$-z_qv+z_qz_k\mathbf1_d$, which is injective in $v$ when $z_q\ne0$.
The vector-shift expression $c_q\odot v+c_q\odot c_k$ is injective in
$v$ when all entries of $c_q$ are nonzero. \hfill$\square$

\apxstatement{apxcorollary}{cor:apx-hadamard-tied}{Corollary}{Tied Hadamard symmetry bottleneck}
For tied $U_q=U_k=U$ and tied shifts,
\[
C_{\odot,\mathrm{tied}}\le\frac{M(M+1)}2.
\]
With raw count decoding,
\[
C_{\odot,\mathrm{tied}}^{(0)}
\le\min\left\{\frac{M(M+1)}2,\mu_T^d\right\}.
\]

\emph{Proof.}
The table satisfies
$\widetilde u_i\odot\widetilde u_j
=\widetilde u_j\odot\widetilde u_i$, so only unordered pairs with
repetition remain. Corollary~\ref{cor:apx-hadamard-count} provides the count
refinement.
\hfill$\square$

\subsection{Transformer Combination-Capacity Bounds}
\label{app:transformer-proofs}

Let sequence length be $s$, head count be $H$, and suppose layer
$\ell$ receives $m_{\ell-1}$ distinguishable finite atoms or sequence
states.  Set
\[
N_{\mathrm{tok},\ell}:=m_{\ell-1}s,
\qquad N_{\mathrm{qk},\ell}:=m_{\ell-1}s^2.
\]
The cap $B_b$ applies jointly to all slots that share branch
parameters.  If branches are position-specific, replace
$\Nfrak(m_{\ell-1}s;q_b,B_b)$ by
$\prod_{t=1}^s\Nfrak(m_{\ell-1};q_{b,t},B_{b,t})$.

\subsubsection{Multi-head attention}

For head $h$ in layer $\ell$, let
$U_{Q,h,\ell},U_{K,h,\ell},U_{V,h,\ell}$ be finite global decoded
alphabets, with cardinalities $q_{Q,h,\ell}$, $q_{K,h,\ell}$, and
$q_{V,h,\ell}$, and image caps $B_{Q,h,\ell}$,
$B_{K,h,\ell}$, and $B_{V,h,\ell}$. Here
$B_b\le\min\{R_b,q_b\}$ for exact realizable unions under the
constant-drive LIF assumptions of Proposition~\ref{prop:apx-branch-budget}.
Under the same assumptions, an unknown union permits the conservative substitution
$(q_b,B_b)=(Q_b^{\mathrm{nom}},\widehat B_b)$. For fixed recovery family
$r\in\{0,z,c\}$, define the canonical finite quotient map
\[
\chi_{h,\ell}^{(r)}:
U_{Q,h,\ell}\times U_{K,h,\ell}\to C_{h,\ell}^{(r)},
\qquad c_{h,\ell}^{(r)}:=|C_{h,\ell}^{(r)}|,
\]
and the fixed-realization quotient-image cap
\[
\bar c_{h,\ell}^{(r)}:=
\min\{c_{h,\ell}^{(r)},B_{Q,h,\ell}B_{K,h,\ell}\}.
\]
The labels in $C_{h,\ell}^{(r)}$ are quotient labels such as the
zero-point invariant triple or the generic pair identity; they are not
unrestricted real scores.

Let $D_{h,\ell}^{\mathrm{real},(r)}(m_{\ell-1},s)$ denote the number
of actually realizable cross-atom score-matrix quotient traces.  Define
\begin{align*}
D_{h,\ell}^{\mathrm{cap},(r)}(m_{\ell-1},s)
:=\min\{&\Nfrak(N_{\mathrm{tok},\ell};q_{Q,h,\ell},B_{Q,h,\ell})
          \Nfrak(N_{\mathrm{tok},\ell};q_{K,h,\ell},B_{K,h,\ell}),\\
        &\Nfrak(N_{\mathrm{qk},\ell};c_{h,\ell}^{(r)},
                         \bar c_{h,\ell}^{(r)})\}.
\end{align*}
Then
$D_{h,\ell}^{\mathrm{real},(r)}
\le D_{h,\ell}^{\mathrm{cap},(r)}$.

The retained interaction observation in the results below consists of
the score quotient and subsequent finite module-interface states.  It
does not separately preserve Q/K operands or up/gate operands.

\apxstatement{apxtheorem}{thm:apx-attention}{Theorem}{Image-capped attention bound}
For head $h$ in layer $\ell$,
\[
K_{\mathrm{Attn},h,\ell}(m_{\ell-1})
\le D_{h,\ell}^{\mathrm{cap},(r)}(m_{\ell-1},s)
\Nfrak(N_{\mathrm{tok},\ell};q_{V,h,\ell},B_{V,h,\ell}).
\]
Consequently,
\[
K_{\mathrm{MHA},\ell}(m_{\ell-1})
\le\prod_{h=1}^H K_{\mathrm{Attn},h,\ell}(m_{\ell-1}).
\]

\emph{Proof.}
The Q and K branches each fill $N_{\mathrm{tok},\ell}$ labeled slots.
Definition~\ref{def:apx-image-count} counts their assignments under the
global alphabets and
fixed-realization image caps.  Independently, the induced score
quotient is an assignment on $N_{\mathrm{qk},\ell}$ slots with global
alphabet $c_{h,\ell}^{(r)}$ and cap
$\bar c_{h,\ell}^{(r)}$.  Every realizable score trace satisfies both
descriptions, so their minimum is an upper bound.  The value assignment
is an additional tuple component, and distinct heads are retained as
separate components; multiplying their cardinality bounds proves both
claims. \hfill$\square$

\paragraph{Preservation under pair-injective recovery.}
\label{app:pair-injective-preservation}
Fix a head and layer, suppress their indices, and let $\mathcal A_{QK}$
be the set of jointly realizable Q/K assignments on the labeled
region--token slots. For a fixed score map $\chi$ that is injective on
ordered operand pairs, the map
\[
F_\chi:\mathcal A_{QK}\longrightarrow
\left\{\text{realizable complete score traces}\right\},\qquad
(Q,K)\longmapsto
\bigl(\chi(q_{a,i},k_{a,j})\bigr)_{a,i,j}
\]
is a bijection. Indeed, if two complete traces agree, injectivity of
$\chi$ gives equality of each corresponding operand pair. Since every
query and key appears in an entry of its complete score matrix ($s\ge1$),
the two assignments agree. Surjectivity holds by the definition of the
trace set. Hence $D^{\mathrm{real}}=|\mathcal A_{QK}|$, with no independence
assumption on Q and K. If the model admits every pair of cap-respecting
branch assignments independently, then $|\mathcal A_{QK}|=L_{QK}$;
combining this with $D^{\mathrm{real}}\le D^{\mathrm{cap}}\le L_{QK}$
yields $D^{\mathrm{real}}=D^{\mathrm{cap}}=L_{QK}$.
\hfill$\square$

\apxstatement{apxcorollary}{cor:apx-active-budget}{Corollary}{Per-atom attention phase boundary}
For fixed positive branch and score caps,
\begin{align*}
g_{QK}
&:=\lim_{m_{\ell-1}\to\infty}
\frac{1}{m_{\ell-1}}\log
\left[
\Nfrak(m_{\ell-1}s;q_{Q,h,\ell},B_{Q,h,\ell})
\Nfrak(m_{\ell-1}s;q_{K,h,\ell},B_{K,h,\ell})
\right]\\
&=s(\log B_{Q,h,\ell}+\log B_{K,h,\ell}),\\
g_S
&:=\lim_{m_{\ell-1}\to\infty}
\frac{1}{m_{\ell-1}}\log
\Nfrak(m_{\ell-1}s^2;c_{h,\ell}^{(r)},
\bar c_{h,\ell}^{(r)})
=s^2\log\bar c_{h,\ell}^{(r)}.
\end{align*}
Thus $g_{\mathrm{Attn}}=\min\{g_{QK},g_S\}$. When the denominator is
positive, equality of the two rates occurs at
\[
s_{\mathrm{crit}}=
\frac{\log B_{Q,h,\ell}+\log B_{K,h,\ell}}
{\log\bar c_{h,\ell}^{(r)}}.
\]

\emph{Proof.}
Apply Corollary~\ref{cor:apx-image-growth} to each assignment count and use
$N_{\mathrm{tok},\ell}=m_{\ell-1}s$ and
$N_{\mathrm{qk},\ell}=m_{\ell-1}s^2$. The minimum of two positive
sequences has the smaller exponential rate. Solving $g_{QK}=g_S$
gives the displayed crossover. \hfill$\square$

\apxstatement{apxcorollary}{cor:apx-operand-observed}{Corollary}{Operand-observed attention trace}
If Q and K operands are retained separately, then
\[
K_{\mathrm{Attn},h,\ell}^{QKSV}(m_{\ell-1})
\le
\Nfrak(N_{\mathrm{tok},\ell};q_{Q,h,\ell},B_{Q,h,\ell})
\Nfrak(N_{\mathrm{tok},\ell};q_{K,h,\ell},B_{K,h,\ell})
\Nfrak(N_{\mathrm{tok},\ell};q_{V,h,\ell},B_{V,h,\ell}).
\]

\emph{Proof.}
Distinct Q/K assignments remain distinct when the operands themselves
are part of the observation; score collisions therefore do not justify
the score-side truncation.  Multiplication by the value assignment
count gives the result. \hfill$\square$

\subsubsection{Hadamard-gated FFN/SwiGLU}

We use the standard gated-FFN/SwiGLU pattern of
\citet{Shazeer2020GLUVariants}. Consider
\[
g(x)=U_{\mathrm{up}}(x)\odot
\psi(U_{\mathrm{gate}}(x)),
\]
where $\psi$ is deterministic and coordinate-wise.  Let
$U_{\mathrm{up},\ell}$ and $U_{\mathrm{gate},\ell}$ have sizes
$q_{\mathrm{up},\ell}$ and $q_{\mathrm{gate},\ell}$, and image caps
$B_{\mathrm{up},\ell}$ and $B_{\mathrm{gate},\ell}$.  Define
\begin{align*}
q_{\mathrm{FFN},\ell}
&:=|\{u\odot\psi(v):u\in U_{\mathrm{up},\ell},
v\in U_{\mathrm{gate},\ell}\}|,\\
B_{\mathrm{FFN},\ell}
&:=\min\{q_{\mathrm{FFN},\ell},
B_{\mathrm{up},\ell}B_{\mathrm{gate},\ell}\}.
\end{align*}

\apxstatement{apxtheorem}{thm:apx-gated-ffn}{Theorem}{Image-capped gated FFN/SwiGLU bound}
The post-product FFN trace satisfies
\begin{align*}
K_{\mathrm{FFN},\ell}(m_{\ell-1})\le\min\{&
\Nfrak(N_{\mathrm{tok},\ell};q_{\mathrm{FFN},\ell},
B_{\mathrm{FFN},\ell}),\\
&\Nfrak(N_{\mathrm{tok},\ell};q_{\mathrm{up},\ell},B_{\mathrm{up},\ell})
 \Nfrak(N_{\mathrm{tok},\ell};q_{\mathrm{gate},\ell},B_{\mathrm{gate},\ell})\}.
\end{align*}

\emph{Proof.}
The global product alphabet has size $q_{\mathrm{FFN},\ell}$.  In one
realization, the product image has at most
$B_{\mathrm{up},\ell}B_{\mathrm{gate},\ell}$ elements and never exceeds
the global alphabet, giving the first assignment count.  Counting the
up and gate assignments separately gives the second.  Both bound the
same post-product trace, so their minimum is valid. \hfill$\square$

If up and gate operands are separately observed, one must retain the
branch-separated second term rather than use product collisions to
merge operand traces.

\apxstatement{apxcorollary}{cor:apx-standard-ffn}{Corollary}{Standard finite-state FFN}
If a non-gated MLP exposes one finite output branch with alphabet
$q_{\mathrm{FFN,std},\ell}$ and image cap
$B_{\mathrm{FFN,std},\ell}$, then
\[
K_{\mathrm{FFN,std},\ell}(m_{\ell-1})
\le\Nfrak(N_{\mathrm{tok},\ell};q_{\mathrm{FFN,std},\ell},
B_{\mathrm{FFN,std},\ell}).
\]

\emph{Proof.}
This is Definition~\ref{def:apx-image-count} applied to the single retained
output branch. It
is also the degenerate gated construction in which the gate exposes one
constant finite symbol. \hfill$\square$

\apxstatement{apxremark}{rem:apx-post-state}{Remark}{Optional post-spike state}
A fixed deterministic output projection can only merge retained trace
states.  If the output is a fresh spike-recovered module, it contributes
another image-capped factor.  For example,
\[
q_{\mathrm{post},\ell}=\sigma(a_{\mathrm{post},\ell})^{d_{\mathrm{post},\ell}},
\quad
B_{\mathrm{post},\ell}=
\min\{R(n_{\mathrm{post},\ell},d_{\mathrm{post},\ell},T_{\mathrm{post},\ell}),
q_{\mathrm{post},\ell}\}.
\]
Use $K_{\mathrm{post},\ell}=1$ if no fresh output state is retained;
otherwise use $\Nfrak(N_{\mathrm{post}};q_{\mathrm{post},\ell},
B_{\mathrm{post},\ell})$ with the slot count of the exposed interface.

\subsubsection{One-layer and multi-layer bounds}

Let $K_{\mathrm{res},\ell}(m)$ and
$K_{\mathrm{post},\ell}(m)$ be the residual and optional post-spike
assignment counts.  Each is $1$ when no fresh finite state is exposed,
or an image-capped count with the appropriate slot number otherwise.

\apxstatement{apxtheorem}{thm:apx-block}{Theorem}{One-layer image-capped block bound}
Define
\[
K_{\mathrm{Block},\ell}(m):=
K_{\mathrm{res},\ell}(m)
\left[\prod_{h=1}^H K_{\mathrm{Attn},h,\ell}(m)\right]
K_{\mathrm{FFN},\ell}(m)K_{\mathrm{post},\ell}(m).
\]
Then
$\mathrm{Comb}_{\mathrm{Block},\ell}(m)
\le K_{\mathrm{Block},\ell}(m)$ for the retained interaction trace.

\emph{Proof.}
The retained block trace is a tuple consisting of the residual side
state, the score and value traces of all heads, the FFN product trace,
and an optional post-spike trace.  The number of tuples is at most the
product of component counts.  Each component already incorporates its
global alphabet and fixed-realization image cap, so no extra per-atom
power is introduced. \hfill$\square$

\apxstatement{apxtheorem}{thm:apx-depth}{Theorem}{$L$-layer SNN-Transformer bound}
Let
$\mathrm{Trans}^{(L)}=\mathrm{Block}_L\circ\cdots\circ
\mathrm{Block}_1$. For a retained-trace prefix $\tau_{<\ell}$, define
\[
\mathcal E_\ell(\tau_{<\ell})
:=\{\tau_\ell:\text{some admissible realization produces }
(\tau_{<\ell},\tau_\ell)\}.
\]
Assume, uniformly over compatible realizations, that
\[
|\mathcal E_\ell(\tau_{<\ell})|
\le K_{\mathrm{Block},\ell}(m_{\ell-1}).
\]
Any variable finite side state needed to make this union bound valid is part
of the retained prefix. If layer $\ell$ sees at most $m_{\ell-1}$
distinguishable finite sequence states, then
\[
\mathrm{Comb}^{(L)}(m_0)
\le\prod_{\ell=1}^L K_{\mathrm{Block},\ell}(m_{\ell-1}).
\]
Since $m_{\ell-1}\le m_0$,
\[
\mathrm{Comb}^{(L)}(m_0)
\le\prod_{\ell=1}^L K_{\mathrm{Block},\ell}(m_0),
\]
and homogeneous layers give
$\mathrm{Comb}^{(L)}(m_0)\le[K_{\mathrm{Block}}(m_0)]^L$.

\emph{Proof.}
The retained prefixes form a tree. For each node $\tau_{<\ell}$, the displayed
set $\mathcal E_\ell(\tau_{<\ell})$ is the union of next-layer extensions over
all parameter realizations compatible with that trace prefix, not the
extensions of one representative parameter prefix. Hence every node has at
most $K_{\mathrm{Block},\ell}(m_{\ell-1})$ children. Iterating this bound down
the trace-prefix tree gives the product. A deterministic layer maps the
original $m_0$ atoms to at most $m_0$ finite states, uniformly over the
compatible realizations being compared, and every assignment count is
nondecreasing in the slot count. This proves the coarse form and homogeneous
specialization. \hfill$\square$

\apxstatement{apxremark}{rem:apx-fixed-network}{Remark}{Fixed-network state count is different}
For one fixed parameter realization, deterministic maps on finite SNN
states cannot increase the current alphabet and may satisfy
$m_\ell\le m_{\ell-1}$.  This does not contradict growth of
$\mathrm{Comb}^{(L)}$, which counts how many atom-level signatures are
realizable by the architecture class.  Residual paths are treated as
deterministic finite-state maps unless an explicit analog side channel
is introduced.

\subsubsection{Readable scaling, resource matching, and conditional attainment}
\label{app:attainment-resource}

\apxstatement{apxcorollary}{cor:apx-scaling}{Corollary}{Homogeneous count-decoded scaling}
Consider the homogeneous model in
Corollary~\ref{cor:resource-scaling}: model width $D$, head widths
summing to $D$, gated-FFN width $\gamma D$, common latency $T$, and no
new retained residual or post-spike code. Then
\[
\log\mathrm{Comb}^{(L)}(m)
\le (3+2\gamma)msLD\log(T+1).
\]
Under the resource proxies $P=\Theta(LD^2)$,
$F=\Theta(LTD^2)$, and $U=\Theta(LTD)$, the parameter and neuron-update
substitutions give the two comparison scores in
Equation~\ref{eq:resource-scaling-main}. At fixed $F,m,s,\gamma$ and proxy
constants, the dense-compute substitution gives
\[
S_F=\sqrt{L/T}\,\log(T+1).
\]

\emph{Proof.}
Count decoding gives at most $(T+1)^d$ labels to a branch of width $d$.
The assignment count on $ms$ labeled atom--token slots is therefore at
most $(T+1)^{msd}$, regardless of whether the image cap is active.
Across all heads, the Q, K, and V widths each sum to $D$, so the attention
trace contributes at most $(T+1)^{3msD}$. The up and gate branches each
have width $\gamma D$ and contribute at most
$(T+1)^{2\gamma msD}$ together. Product quotients and deterministic
post-processing cannot increase either count. Multiplying the block
factor over $L$ layers and taking logarithms proves the first display.

For fixed architecture constants, $D=\Theta(\sqrt{P/L})$ under a
parameter budget, $D=\Theta(\sqrt{F/(LT)})$ under dense compute, and
$D=\Theta(U/(LT))$ under neuron updates. Substitution gives respectively
$S_P=\sqrt L\log(T+1)$,
$S_F=\sqrt{L/T}\log(T+1)$, and
$S_U=\log(T+1)/T$. If $E=\alpha F+\beta U$, the corresponding width is the positive
solution of $\alpha D^2+\beta D=E/(LT)$, and substitution gives the
envelope comparison under this declared energy proxy. Finally, if equal-width designs have
the same serial latency $\tau=\Theta(LT)$, substituting
$L=\Theta(\tau/T)$ leaves the factor $\log(T+1)/T$.
\hfill$\square$

For an ordinary component $c$ in layer $\ell$, let
$\mathcal T_{c,\ell}^{\mathrm{real}}(m)$ be its actually realizable
finite trace set.  With alphabet $q_{c,\ell}$, image cap
$B_{c,\ell}$, and slot count $N_{c,\ell}(m)$, define
\[
\mathcal T_{c,\ell}^{\mathrm{cap}}(m)
:=\{\tau:[N_{c,\ell}(m)]\to[q_{c,\ell}]:
|\operatorname{Im}(\tau)|\le B_{c,\ell}\}.
\]
Then
\[
\mathcal T_{c,\ell}^{\mathrm{real}}(m)
\subseteq\mathcal T_{c,\ell}^{\mathrm{cap}}(m),
\qquad
|\mathcal T_{c,\ell}^{\mathrm{cap}}(m)|
=\Nfrak(N_{c,\ell}(m);q_{c,\ell},B_{c,\ell}).
\]
For a QK score component, let
$\mathcal T_{QK,h,\ell}^{\mathrm{real},(r)}(m)$ denote its real set of
score-quotient traces and let its size be
$D_{h,\ell}^{\mathrm{real},(r)}(m,s)$.  The two-budget envelope gives
$D_{h,\ell}^{\mathrm{real},(r)}
\le D_{h,\ell}^{\mathrm{cap},(r)}$.

The real block trace set need not be a Cartesian product because
components share inputs or parameters.  It only satisfies
\[
\mathcal T_{\mathrm{Block},\ell}^{\mathrm{real}}(m)
\subseteq
\mathcal T_{\mathrm{res},\ell}^{\mathrm{real}}(m)
\times\prod_{h=1}^H\left(
\mathcal T_{QK,h,\ell}^{\mathrm{real},(r)}(m)
\times\mathcal T_{V,h,\ell}^{\mathrm{real}}(m)\right)
\times\mathcal T_{\mathrm{FFN},\ell}^{\mathrm{real}}(m)
\times\mathcal T_{\mathrm{post},\ell}^{\mathrm{real}}(m).
\]
Set
$K_{\mathrm{Block},\ell}^{\mathrm{real}}(m)
:=|\mathcal T_{\mathrm{Block},\ell}^{\mathrm{real}}(m)|$; then
$K_{\mathrm{Block},\ell}^{\mathrm{real}}(m)
\le K_{\mathrm{Block},\ell}(m)$.

\apxstatement{apxproposition}{prop:apx-product-attainment}{Proposition}{Sufficient conditions for attaining the retained-trace product envelope}
Fix an $m$-atom front-end partition and suppose:
\begin{enumerate}
\item a finite residual spike path preserves a persistent tag $e_i$ for
      every atom through every layer;
\item every Q, K, V, up, gate, residual, and optional post-spike branch
      is image-capped lookup complete, meaning every capped assignment
      on its slots is realizable;
\item different heads, branches, and layers have independently
      addressable coordinates or parameter blocks, and prescribed score
      traces are generated by compatible Q/K assignments; and
\item the observation retains the specified layer-wise interaction
      trace, or an injective finite encoding of it.
\end{enumerate}
Lookup completeness here concerns all atom--token slots; the construction
below realizes it using persistent slot-specific tags.
Then
\[
\operatorname{TraceComb}^{(L)}(m)
=\prod_{\ell=1}^L
K_{\mathrm{Block},\ell}^{\mathrm{real}}(m).
\]
If all local closed-form envelopes, including the active score
envelopes, are simultaneously attained, then
\[
\operatorname{TraceComb}^{(L)}(m)
=\prod_{\ell=1}^L K_{\mathrm{Block},\ell}(m).
\]

\emph{Proof.}
Theorems~\ref{thm:apx-block}--\ref{thm:apx-depth} give the upper bound: a
retained network trace is
specified by its layer-wise component traces.  For the reverse
inequality, choose one admissible real block trace at every layer.
Lookup completeness realizes each prescribed ordinary branch
assignment; score compatibility realizes each prescribed quotient
trace with admissible Q/K assignments.  Independent coordinates or
parameter blocks prevent choices for different components and layers
from interfering.  Persistent tags keep every original atom
addressable at every depth, so every tuple in
$\prod_{\ell=1}^L\mathcal T_{\mathrm{Block},\ell}^{\mathrm{real}}(m)$
is realized.  This proves the first equality.  Simultaneous equality of
each real component set with its closed-form envelope yields the second.
\hfill$\square$

\apxstatement{apxcorollary}{cor:apx-near-tight}{Corollary}{Near-tight tagged count-code construction}
Fix $m,s,L,T$ and $\gamma$, and let the total model width satisfy
$D>ms$. There is a count-decoded LIF Transformer with persistent finite
tags, generic vector-shift recovery in attention, and injective Hadamard
recovery in the gated FFN whose retained-trace capacity satisfies
\[
\log\operatorname{TraceComb}^{(L)}(m)
\ge (3+2\gamma)msL(D-ms)\log(T+1).
\]
Consequently, the ratio between its exponent and the upper exponent of
Corollary~\ref{cor:apx-scaling} is at least $1-ms/D$ and tends to one as
$D/(ms)\to\infty$.
If the tags are supplied outside the counted width, the upper exponent
is attained exactly.

\emph{Proof.}
Index the $ms$ atom--token slots by $r=(i,t)$ and reserve a one-hot tag $e_r$
that is copied unchanged through every residual path. Put
$\widetilde D=D-ms$ and use the remaining coordinates for finite codes.
For one LIF output coordinate, every count $0,\ldots,T$ occurs on a
nonempty interval of constant scalar drives in the tight construction
of Lemma~\ref{lem:apx-lif-regions}. Given an arbitrary desired count at each
slot, a linear
lookup row on the one-hot tags can therefore place the scalar drive of
slot $r$ in the corresponding interval. Repeating this independently
over output coordinates realizes every map from the $ms$ slots to
$\{0,\ldots,T\}^{d}$ for a branch of width $d$.

Allocate independent lookup rows to Q, K, and V branches in every head,
with head widths summing to $\widetilde D$. Generic vector shifts make
the dot-product quotient injective on every ordered Q/K pair, so the
retained attention score and value trace realizes
$(T+1)^{3ms\widetilde D}$ choices per layer. Give each of the up and
gate branches $\gamma\widetilde D$ independent coordinates and use a
generic injective Hadamard recovery; their retained product realizes
$(T+1)^{2\gamma ms\widetilde D}$ further choices. Independent parameter
blocks prevent these choices from interfering, and persistent tags keep
the same slots addressable after every layer.
Proposition~\ref{prop:apx-product-attainment} therefore
multiplies the choices over $L$ layers, giving
\[
\operatorname{TraceComb}^{(L)}(m)
\ge (T+1)^{(3+2\gamma)msL\widetilde D}.
\]
Taking logarithms and substituting $\widetilde D=D-ms$ proves the claim.
When tags are external, $\widetilde D=D$. The lookup matrices use at
most $O(Dms)$ parameters per branch, which is within the standard
$\Theta(D^2)$ layer budget when $D\ge ms$; the parameter, dense-compute,
and update scalings of Corollary~\ref{cor:apx-scaling} are therefore
preserved.
\hfill$\square$

\apxstatement{apxcorollary}{cor:apx-output}{Corollary}{A fixed output readout is a trace quotient}
For each fixed front end $\phi$, suppose that the final output assignment is a
fixed function of the retained trace assignment, independent of the varied
downstream parameters. Then
\[
\operatorname{OutComb}^{(L)}(m)
\leq
\operatorname{TraceComb}^{(L)}(m).
\]
For a fixed front end, equality holds exactly when the induced map on the
realizable trace-assignment set is injective.

\emph{Proof.}
For a fixed $\phi$, let $\mathcal T_\phi$ be the realizable retained
trace-assignment set and write the output-assignment set as
$G_\phi(\mathcal T_\phi)$, where $G_\phi$ is independent of the varied
parameters. Its cardinality is at most $|\mathcal T_\phi|$, with equality
exactly when $G_\phi$ is injective on this set. Taking the supremum over
admissible front ends proves the inequality. \hfill$\square$

\apxstatement{apxremark}{rem:apx-decoder-depth}{Remark}{Decoder and recovery choices propagate through depth}
For each branch,
\[
Q_b^{\mathrm{nom}}=\sigma(a_b)^{d_b},\qquad
\widehat B_b=\min\{R(n_b,d_b,T_b),Q_b^{\mathrm{nom}}\}.
\]
Count decoding gives
$\sigma(a_b)=T_b+1$ and
$Q_b^{\mathrm{nom}}=(T_b+1)^{d_b}$; a temporal decoder with all subset
sums distinct gives $\sigma(a_b)=2^{T_b}$ and
$Q_b^{\mathrm{nom}}=2^{d_bT_b}$. These nominal quantities yield the
closed-form envelope; an exact realizable union may be smaller.
Recovery changes the
finite score quotient alphabet $c_{h,\ell}^{(r)}$ and its assignment
term
\[
\Nfrak(N_{\mathrm{qk},\ell};c_{h,\ell}^{(r)},
\bar c_{h,\ell}^{(r)}),
\quad
\bar c_{h,\ell}^{(r)}=
\min\{c_{h,\ell}^{(r)},B_{Q,h,\ell}B_{K,h,\ell}\}.
\]
These factors propagate through
\[
\mathrm{Comb}_r^{(L)}(m_0)
\le\prod_{\ell=1}^L K_{\mathrm{Block},\ell}^{(r)}(m_{\ell-1}).
\]
The layer product amplifies local decoder and quotient differences, but
only through image-capped assignment counts, not an unconstrained
per-atom power.

Under full count alphabets,
$q_Q=q_K=(T+1)^d$.  Raw dot-product attention has
$c_{h,\ell}^{(0)}\le dT^2+1$, while generic vector-shift recovery has
$c_{h,\ell}^{(c)}=(T+1)^{2d}$.  Raw Hadamard attention has
$c_{\odot,h,\ell}^{(0)}\le\mu_T^d$, whereas generic scalar zero-point
and vector-shift recovery attain $q_Qq_K$.  In every case, the replacement
enters the same image-capped score term and then the same block product.

\section{Numerical Validation Details}
\label{app:numerical-details}

This appendix quantifies the state-exposure correction, tests product recovery
on a complete finite alphabet, and examines the crossover and tightness of
the two-budget envelope. Static architecture profiles and trained-model
experiments connect these finite counts to larger attention systems.
All logarithms in this appendix use base 10.

\subsection{Magnitude of the state-exposure correction}
\label{app:b1}

We quantify how much the state-exposure constraint tightens the
independent-slot count $Q^N$. Here, $N$ denotes the number of fixed input
slots evaluated under the same branch parameters. For count decoding, a
width-$d$ branch with latency $T$ has nominal alphabet size $Q=(T+1)^d$;
for the distinct-subset-sum decoder, $Q=2^{Td}$. We instantiate
$B=\min\{R(n,d,T),Q\}$ using the inherited LIF region bound, giving a
computable upper bound on the number of jointly exposable states.
We compare $Q^N$ with the image-capped assignment envelope
$\Nfrak(N;Q,B)$ over $n\in\{1,2,3\}$, $d\in\{1,2,4,8\}$,
$T\in\{1,2,3,4\}$, both decoders, and
$N\in\{2,3,4,5,6,8,12,16,24,32\}$, for 960 finite configurations.

The correction is active exactly when $B<\min\{N,Q\}$, which occurs in
107 of the 960 configurations; the remaining 853 retain $Q^N$.
Among these active cases, $\log_{10}(Q^N/\Nfrak(N;Q,B))$ has median
$0.80$ (approximately $6.3\times$) and maximum $30.57$.
The maximum occurs at $(n,d,T,N)=(1,8,1,32)$, where $Q=256$, $B=9$,
$\log_{10}Q^N=77.064$, and $\log_{10}\Nfrak(N;Q,B)=46.494$.
At $T=1$, the two decoders coincide, so both attain the same maximum
(Figure~\ref{fig:core-experiments}(c)).

These results quantify the finite-size reduction induced by the
state-exposure cap in Proposition~\ref{prop:branch}. They are consistent
with Corollary~\ref{cor:per-atom}, which shows that, for fixed $Q$ and $B$,
the asymptotic per-slot growth rate of the assignment envelope is
$\log B$ rather than $\log Q$.
These calculations quantify the state-exposure correction and are not
intended as an estimate of the exact capacity of a particular LIF
parameterization.

\subsection{Recovery on a complete finite alphabet}
\label{app:b2}

We isolate how product collisions limit key identification using the
constructed alphabet $U_K=\{0,1,2\}^4$, with $T=2$, $d=4$, and
$|U_K|=81$, and a silent query $q=0$. This construction does not assume
that a particular LIF branch jointly realizes the entire alphabet.
For fixed recovery maps, raw dot scores collapse all keys to one class,
scalar recovery distinguishes the nine coordinate sums, and generic vector
recovery distinguishes all 81 keys. Hadamard products yield one raw class
and 81 classes under either recovery. Enumeration over the complete
alphabet gives the class
counts in Table~\ref{tab:recovery-retrieval}, consistent with
Theorem~\ref{thm:product-quotients}. For 81 equiprobable keys and $C$
fixed score classes, score-only identification accuracy is at most $C/81$.

To test whether these distinctions are accessible to a common readout,
we use a $4\!\to\!64\!\to\!81$ ReLU MLP in every condition, repeating a
scalar dot score across four input coordinates. All 81 keys form one
training batch; accuracy is evaluated on this same complete alphabet.
We train for 800 epochs with Adam~\citep{KingmaBa2015Adam}, learning rate
$10^{-2}$, and five seeds, and report final-epoch accuracy.
Scores are not normalized. Scalar and vector shifts are initialized from
$\mathcal N(0,0.1^2)$ and optimized jointly with the MLP.
This readout optimization selects a recovery map and classifier; it does
not redefine the quotient associated with a fixed map.

\begin{table}[htbp]
\centering\small
\setlength{\tabcolsep}{5pt}
\caption{Fixed-map product classes and key-identification accuracy on the
complete 81-key alphabet. Readout accuracy is the mean $\pm$ sample SD
over five seeds; zero SDs are omitted. The ceiling $C/81$ concerns a fixed
score map, whereas the readout jointly optimizes recovery and classifier
parameters.}
\label{tab:recovery-retrieval}
\begin{tabular}{@{}llrrc@{}}
\toprule
Operator & Recovery & Classes $C$ & Ceiling $C/81$ & Readout accuracy \\
\midrule
Dot & Raw & 1 & 0.012 & 0.012 \\
Dot & Scalar & 9 & 0.111 & 0.111 \\
Dot & Vector & 81 & 1.000 & $0.973\pm0.022$ \\
Hadamard & Raw & 1 & 0.012 & 0.012 \\
Hadamard & Scalar & 81 & 1.000 & 1.000 \\
Hadamard & Vector & 81 & 1.000 & 1.000 \\
\bottomrule
\end{tabular}
\end{table}

Raw and scalar dot readouts reach their class-based ceilings, while vector
dot recovery achieves $0.973\pm0.022$; both recovered Hadamard readouts
reach $1.000$. Across three control seeds, evaluation-time score-row
shuffling yields accuracy between $0.000$ and $0.012$, and replacing
scores by their mean yields $0.012$, close to chance $1/81$.
These results connect surviving product classes to key identification
under the stated readout, without asserting generalization to unseen keys.

\subsection{Crossover between the branch and score budgets}
\label{app:b3}

We study when recovery enlarges the attention envelope in an abstract
capped finite assignment model. Both branches use
$U_Q=U_K=\{0,1\}^2=\{(0,0),(0,1),(1,0),(1,1)\}$, and any slot
assignment using at most $B_Q$ or $B_K$ distinct states is admitted on
its respective branch. This model specifies admissible assignments
directly, independently of a concrete LIF realization. Let $m$ be the
number of retained front-end states and $s$ the token count, so that
$N_{\rm tok}=ms$ and $N_{\rm qk}=ms^2$. Pair enumeration gives dot-product
quotient sizes $c_{\rm raw}=3$, $c_{\rm scalar}=10$, and
$c_{\rm vector}=16$ for generic fixed recovery maps. The budgets are
\begin{align*}
L_{QK}&=\Nfrak(ms;4,B_Q)\,\Nfrak(ms;4,B_K),\\
L_S^{(r)}&=\Nfrak\!\left(ms^2;c_r,\min\{c_r,B_QB_K\}\right),&
D_{\rm cap}^{(r)}&=\min\{L_{QK},L_S^{(r)}\}.
\end{align*}

\begin{figure}[htbp]
  \centering
  \includegraphics[width=\textwidth]{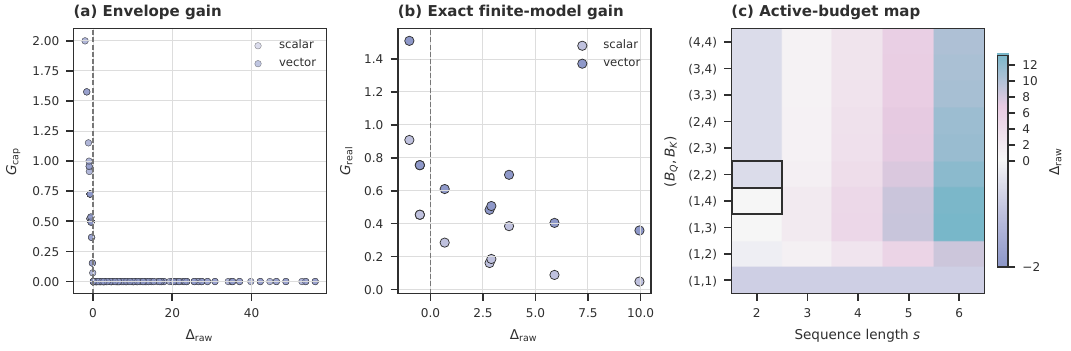}
  \caption{Two-budget crossover for independent assignments on the
  four-state alphabet. (a) Envelope gains $G_{\rm cap}$ over 240
  configurations. (b) Realized gains $G_{\rm real}$ in ten exactly
  enumerated finite models. (c) The raw budget gap $\Delta_{\rm raw}$
  at $m=1$ for the ten cap pairs with $B_Q\le B_K$; negative values are
  score-limited and positive values are branch-limited.
  Scalar and vector denote the two recovery rules.}
  \label{fig:two-budget-validation}
\end{figure}

The sweep crosses $m\in\{1,2,4\}$, $s\in\{2,\ldots,6\}$, and
$B_Q,B_K\in\{1,\ldots,4\}$, giving 240 configurations. We locate each
configuration relative to the crossover using
\[
\Delta\equiv\Delta_{\rm raw}
=\log_{10}\!\left(L_S^{\rm raw}/L_{QK}\right).
\]
There are 41 score-limited configurations ($\Delta<0$) and 199
branch-limited configurations ($\Delta>0$). For recovery $r$, the
envelope gain in Figure~\ref{fig:two-budget-validation}(a) is
$G_{\rm cap}^{(r)}=\log_{10}(D_{\rm cap}^{(r)}/D_{\rm cap}^{\rm raw})$.
Both scalar and vector recovery enlarge the envelope in all 41
score-limited cases and leave it unchanged in all 199 branch-limited cases.

We also exactly enumerate ten tractable capped finite models.
For each admissible pair of Q/K assignments, we form the complete
$ms^2$-entry score-class trace; $D_{\rm real}^{(r)}$ counts the distinct
complete traces, rather than distinct individual scores.
The corresponding realized gain is
$G_{\rm real}^{(r)}=\log_{10}(D_{\rm real}^{(r)}/D_{\rm real}^{\rm raw})$.
Figure~\ref{fig:two-budget-validation}(b) shows positive realized gains
also in branch-limited cases: recovery can increase $D_{\rm real}$
while $D_{\rm cap}$ remains unchanged. The active-budget crossover
therefore determines sensitivity of the envelope, while compatibility
among scores sharing Q/K operands can still limit its attainment.

\subsection{Tightness of the two-budget envelope}
\label{app:b4}

To measure how much compatibility among shared operands restricts
attainment of the envelope, we use the same four-state alphabet as in
Appendix~\ref{app:b3}. We compare dot and Hadamard products, raw, scalar,
and vector recovery, and independent versus tied Q/K assignments over
ten tractable settings, giving 120 exactly enumerated configurations.
Tied means that Q and K use the same slot assignment, with shared cap
$\min\{B_Q,B_K\}$; it does not mean that their recovery shifts are tied.
Its matched branch budget is therefore
$\Nfrak(ms;4,\min\{B_Q,B_K\})$, whereas independent assignments use the
two-branch budget $L_{QK}$. We report
$\tau_{\log}=\log D_{\rm real}/\log D_{\rm cap}$ only for
$D_{\rm cap}>1$.

For independent assignments, median $\tau_{\log}$ is $0.855$ for raw dot,
$0.915$ for scalar dot, and $0.935$ for raw Hadamard
(Table~\ref{tab:envelope-tightness}). Vector dot and both recovered
Hadamard channels attain their respective envelopes in every tested
configuration. For these pair-injective channels, the preservation identity
in Appendix~\ref{app:pair-injective-preservation} explains the equality:
independent capped assignments exhaust the branch budget, so
$D_{\rm real}=|\mathcal A_{QK}|=L_{QK}=D_{\rm cap}$.
Tied raw Hadamard also attains its matched envelope,
with median $1.000$. These ratios compare tightness against the appropriate
budget in each condition; they do not imply that tying increases capacity.
The tied raw-Hadamard equality is an enumeration result for the tested
configurations; the pair-injective identity does not apply to that channel.

\begin{table}[htbp]
\centering\small
\setlength{\tabcolsep}{6pt}
\caption{Median logarithmic tightness over ten finite settings per
condition. Independent and tied Q/K are compared with their respective
two-branch and one-branch envelopes. Every condition with median $1.000$
also has minimum and maximum $1.000$ across the tested settings.}
\label{tab:envelope-tightness}
\begin{tabular}{@{}llcc@{}}
\toprule
Operator & Recovery & Independent Q/K & Tied Q/K \\
\midrule
Dot & Raw & 0.855 & 0.870 \\
Dot & Scalar & 0.915 & 0.870 \\
Dot & Vector & 1.000 & 1.000 \\
Hadamard & Raw & 0.935 & 1.000 \\
Hadamard & Scalar & 1.000 & 1.000 \\
Hadamard & Vector & 1.000 & 1.000 \\
\bottomrule
\end{tabular}
\end{table}

A concrete incompatibility occurs at $m=1$, $s=2$, and
$|U_Q|=|U_K|=B_Q=B_K=4$. Independent assignments give $L_{QK}=256$,
while raw dot scores give $L_S=81$ and $D_{\rm cap}=81$;
enumeration yields only $D_{\rm real}=45$ complete score matrices.
For example,
$\left[\begin{smallmatrix}2&0\\0&1\end{smallmatrix}\right]$
cannot equal $QK^\top$ for binary two-dimensional row operands.
Its top-left entry forces $q_1=k_1=(1,1)$; the zero off-diagonal
entries then force $q_2=k_2=0$, contradicting the bottom-right entry.
Under vector recovery, the pair-injective quotient instead gives
$D_{\rm real}=D_{\rm cap}=256$ for these independent assignments.
Thus a valid envelope need not be attained by a raw product channel,
even though recovery can attain it in the same finite model.

\FloatBarrier
\subsection{Static budget regimes under declared architecture profiles}
\label{app:b5}

We evaluate the active term of the declared full-count envelope when its dimensional parameters are matched to SDT-V3-S and SDT-V3-L~\citep{Yao2025SDTV3}.
These are static architecture profiles, rather than measurements of
learned state occupancy. Each profile has six stage-3 and two stage-4
attention layers, with eight heads. Stage widths are $128/192$ for S
and $256/360$ for L, giving head widths $d=16/24$ and $d=32/45$,
respectively. We use the full-count interface at $T=4$, so each Q/K
head has nominal alphabet $Q=(T+1)^d=5^d$, independent Q/K assignments,
and the geometric cap $B=\min\{R(D,d,4),Q\}$ at stage input width $D$.
The raw-dot score alphabet is relaxed to $c_{\rm raw}=16d+1$,
whereas generic vector recovery has $c_{\rm vector}=Q^2$.

The retained-state budget $m$ sets $N_{\rm tok}=ms$ and
$N_{\rm qk}=ms^2$ as in Appendix~\ref{app:b3}. At the standard
sequence length $s=196$, all eight attention layers in each profile
are branch-limited, and vector recovery leaves their envelopes unchanged.
This conclusion holds throughout $m\in\{1,2,4,8,16,64,256,1000\}$.
The Q/K exposure caps are inactive in these profiles, so
$\log_{10}L_{QK}=2ms\,d\log_{10}5$ and the branch-limited
$\log_{10}D_{\rm cap}/m$ is independent of $m$.
The absence of a further image-cap reduction still leaves the
shared-operand restriction: Q/K states occupy $ms$ token slots,
rather than $ms^2$ independently assignable score slots.

At $m=1000$, shortening the L profile to $s=16$ or $s=8$ makes
all eight layers score-limited and recovery-sensitive
(Table~\ref{tab:architecture-profile}). A layer is called
recovery-sensitive when
$\log_{10}D_{\rm cap}^{\rm vector}
-\log_{10}D_{\rm cap}^{\rm raw}>10^{-3}$ for its head profile.
The switch follows the linear token dependence of the branch budget
and the quadratic token-pair dependence of the score budget.
The shorter sequences are evaluations of the same declared dimensions,
not results from separately trained models.

\begin{table}[htbp]
\centering\small
\setlength{\tabcolsep}{5pt}
\caption{Active terms of the declared full-count envelope for SDT-V3 dimensional profiles with dot scores,
$T=4$, and $m=1000$. Counts are out of eight attention layers.
Branch- and score-limited refer to the raw-score envelope;
recovery-sensitive denotes an envelope increase under vector recovery.}
\label{tab:architecture-profile}
\begin{tabular}{@{}lrrrr@{}}
\toprule
Profile & Tokens $s$ & Branch-limited & Score-limited & Recovery-sensitive \\
\midrule
SDT-V3-S & 196 & 8 & 0 & 0 \\
SDT-V3-L & 196 & 8 & 0 & 0 \\
SDT-V3-L & 16 & 0 & 8 & 8 \\
SDT-V3-L & 8 & 0 & 8 & 8 \\
\bottomrule
\end{tabular}
\end{table}

\paragraph{An active exposure cap in a shared LIF branch.}
Consider two count-decoded neurons at $T=1$ with threshold one and zero initial
potential. Each has its own affine drive $wx+b$, shared across the ordered
inputs $x=0,\ldots,N-1$. The branch alphabet has $Q=4$ states. Each neuron
changes state at most once along the line, so the joint state takes at most
three values; distinct cuts attain $B=3$. The image-capped envelope is
$\Nfrak(N;4,3)=4\cdot3^N-6\cdot2^N+4$. To count realizable assignments,
observe that each neuron fires on a prefix or suffix of the ordered inputs.
Counting each constant pattern once gives $2N$ patterns per neuron and
$(2N)^2$ joint assignments.

\setcounter{table}{5}
\begin{table}[htbp]
\centering
\caption{Exact counts on the same ordered inputs as only $N$ varies.}
\label{tab:image-cap}
\small
\begin{tabular}{@{}rrrr@{}}
\toprule
$N$ & Independent ($4^N$) & Image-capped ($B=3$) & Realizable ($4N^2$) \\
\midrule
4  & 256           & 232         & 64 \\
8  & 65,536        & 24,712      & 256 \\
12 & 16,777,216    & 2,101,192   & 576 \\
16 & 4,294,967,296 & 171,793,672 & 1,024 \\
\bottomrule
\end{tabular}
\end{table}
\setcounter{table}{3}

The cap alone excludes $9.4\%$ of independent assignments at $N=4$ and $96.0\%$
at $N=16$. It reduces the per-slot exponential rate from $\log 4$ to $\log 3$.
The threshold geometry further restricts the realized family to polynomial
growth, with $N^{-1}\log(4N^2)\to0$. For the SDT-V3 profiles above, undoing
the fixed MultiSpike scale gives coordinates in $\{0,\ldots,4\}$, to which the
finite-alphabet product analysis applies directly. Using a geometric cap
derived for constant-drive LIF dynamics additionally requires those
dynamical assumptions.

\FloatBarrier

\subsection{Recovery in trained spike-driven Transformers}
\label{app:b6}

\paragraph{Models and data.}
We evaluate SDT-V3-S and SDT-V3-L~\citep{Yao2025SDTV3}, trained from
scratch on ImageNet-1K for 300 epochs, using the final trained model of
each size. The models have approximately 5.1M and 19.0M parameters,
respectively, with six stage-3 and two stage-4 attention layers and eight
heads per layer. Their stage-3/stage-4 head dimensions are $16/24$ for S
and $32/45$ for L. Model parameters and batch-normalization statistics
remain fixed throughout the analysis.

Both models use the same fixed 100-class ImageNet
subset~\citep{Deng2009ImageNet}, with 10,000 training, 2,000 development,
and 2,000 test images for the probe. Probe training and development images
are disjoint subsets of the official training split; test images come from
the official validation split. We extract post-MultiSpike Q/K states from
every attention layer and undo the fixed output scale of $1/4$ to obtain
integer counts in $\{0,\ldots,4\}$.

\paragraph{Fixed recovery maps.}
For a query $q$ and key $k$, we compare
\begin{align}
s_{\rm raw}(q,k)&=q^\top k,\\
s_{\rm scalar}(q,k)&=(q-\alpha_q\mathbf 1)^\top(k-\alpha_k\mathbf 1),\\
s_{\rm vector}(q,k)&=(q+c_q)^\top(k+c_k).
\end{align}
For each layer and head, Q and K shifts are independently sampled and
then fixed across images and positions. We use three recovery seeds.
Scalar shifts follow $\alpha\sim\mathrm{Unif}[-2,2]$; vector directions
are normalized standard-normal draws with
$\lVert c\rVert_2=\sqrt d\,|\alpha|$, matching the scalar shift norm at
head dimension $d$. Recovery parameters are not optimized. Expanded score
expressions are evaluated in FP64 and grouped by exact equality, without
additional rounding. Raw dot products and canonical grouping statistics
use integer arithmetic. Computed scalar and vector class counts agree
with their canonical counterparts in all evaluated rows.

\paragraph{Collision measurement.}
We fix eight query positions per head and use the same positions across
images, layers, models, and recovery conditions. Each query is compared
against all 196 native keys, deduplicated by equality of the complete
integer key vector. For a row with $M>1$ distinct keys and $C_r$ distinct
scores under recovery $r$, normalized distinct-key loss is
\begin{equation}
\ell_r=\frac{M-C_r}{M-1}.
\label{eq:realdata-loss}
\end{equation}
Excluding rows with only one distinct key leaves 1,023,872 valid S rows
and 1,024,000 valid L rows. We average valid head--query rows within each
image, average the three fixed shifts for scalar and vector recovery,
and then average across the 2,000 test images. Confidence intervals use
2,000 paired image-bootstrap replicates. We also repeat the calculation
after excluding queries whose original count vectors are identically zero.

\begin{figure}[htbp]
  \centering
  \includegraphics[width=\textwidth]{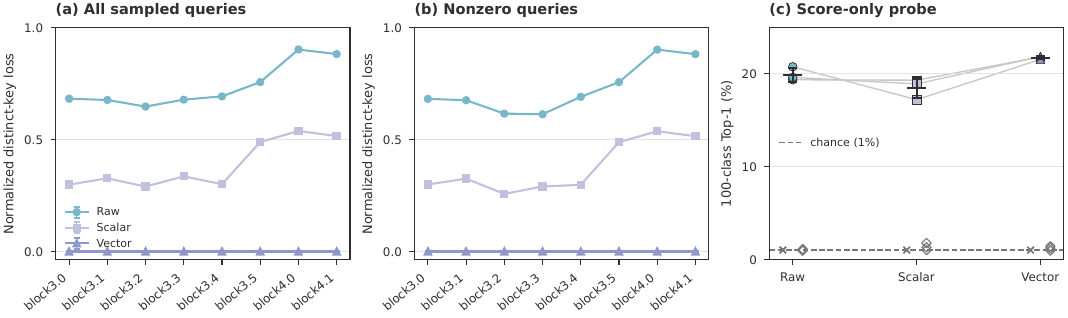}
  \caption{Recovery in frozen SDT-V3-S attention states. (a,b) Collision loss
  with all sampled queries and with nonzero queries; error bars are 95\%
  image-bootstrap intervals. (c) Three-run score-only Top-1, with mean
  $\pm$ sample SD and evaluation-time controls.}
  \label{fig:frozen-recovery}
\end{figure}

\paragraph{Layerwise results.}
Both models exhibit the raw $>$ scalar $>$ vector loss ordering in every
layer, including after zero queries are excluded
(Table~\ref{tab:realdata-layer-loss}). No vector-recovery collision is
detected in any evaluated row. In the final S layer, raw and scalar losses
are $0.881$ and $0.515$, with 95\% image-bootstrap intervals
$[0.880,0.882]$ and $[0.513,0.517]$, respectively. For L, the corresponding
losses are $0.870$ and $0.437$, with intervals $[0.869,0.870]$ and
$[0.435,0.438]$. Collision severity varies across layers and model sizes,
while the recovery ordering is preserved.
Figure~\ref{fig:frozen-recovery}(a,b) illustrates the S results.
\paragraph{Score-only class readout.}
We train identical MLP readouts on the final attention layer. Sixteen
positions on a $4\times4$ sampling grid within the native $14\times14$
token grid define a $16\times16$ score submatrix per head. Concatenating
the eight heads gives 2,048 input features for a
$2048\!\to\!256\!\to\!100$ ReLU MLP. Only the readout is trained.
We use AdamW with learning rate $10^{-3}$, weight decay $10^{-4}$,
batch size 256, and at most 50 epochs. Features are standardized using
the probe training split, and model selection uses development loss.

\begin{table}[htbp]
\centering\small
\setlength{\tabcolsep}{5pt}
\caption{Layerwise normalized distinct-key loss on the two frozen models.
Scalar results average three fixed recovery seeds. Vector loss is zero in
every evaluated row for both query sets and is omitted from the columns.}
\label{tab:realdata-layer-loss}
\label{tab:realdata-layer-loss-l}
\begin{tabular}{@{}llrrrr@{}}
\toprule
& & \multicolumn{2}{c}{All sampled queries}
    & \multicolumn{2}{c}{Nonzero queries} \\
\cmidrule(lr){3-4}\cmidrule(lr){5-6}
Model & Layer & Raw & Scalar & Raw & Scalar \\
\midrule
SDT-V3-S & block3.0 & .682 & .298 & .681 & .299 \\
& block3.1 & .676 & .326 & .675 & .325 \\
& block3.2 & .646 & .290 & .615 & .257 \\
& block3.3 & .677 & .335 & .612 & .290 \\
& block3.4 & .692 & .300 & .690 & .297 \\
& block3.5 & .756 & .488 & .755 & .488 \\
& block4.0 & .901 & .537 & .901 & .536 \\
& block4.1 & .881 & .515 & .880 & .514 \\
\midrule
SDT-V3-L & block3.0 & .754 & .287 & .754 & .287 \\
& block3.1 & .719 & .377 & .681 & .321 \\
& block3.2 & .889 & .524 & .873 & .513 \\
& block3.3 & .892 & .525 & .892 & .524 \\
& block3.4 & .905 & .559 & .905 & .557 \\
& block3.5 & .899 & .537 & .899 & .537 \\
& block4.0 & .896 & .555 & .894 & .548 \\
& block4.1 & .870 & .437 & .870 & .436 \\
\bottomrule
\end{tabular}
\end{table}

\begin{table}[htbp]
\centering\small
\setlength{\tabcolsep}{5pt}
\caption{Score-only test Top-1 accuracy (\%) over three recovery/probe
runs per frozen model. SD denotes the sample standard deviation of these
runs, not variation across backbone-training seeds.}
\label{tab:realdata-probe-runs}
\label{tab:realdata-probe-runs-l}
\begin{tabular}{@{}llrrrc@{}}
\toprule
Model & Recovery & Run 0 & Run 1 & Run 2 & Mean $\pm$ SD \\
\midrule
SDT-V3-S & Raw & 19.35 & 19.60 & 20.75 & $19.90\pm0.75$ \\
& Scalar & 19.30 & 18.90 & 17.20 & $18.47\pm1.12$ \\
& Vector & 21.80 & 21.85 & 21.55 & $21.73\pm0.16$ \\
\midrule
SDT-V3-L & Raw & 18.65 & 17.65 & 19.10 & $18.47\pm0.74$ \\
& Scalar & 16.10 & 14.15 & 13.40 & $14.55\pm1.39$ \\
& Vector & 21.15 & 16.25 & 21.40 & $19.60\pm2.90$ \\
\bottomrule
\end{tabular}
\end{table}

Vector recovery improves mean Top-1 over raw scores by 1.83 percentage
points for S and 1.13 points for L (Table~\ref{tab:realdata-probe-runs}).
The L vector results vary more across runs, and the improvement is not
uniform across run indices. Scalar recovery reduces collision loss but
lowers mean readout accuracy in both models, demonstrating that improved
local separation need not yield better accuracy for this readout.
Evaluation-time constant-feature controls give 1.00\% accuracy;
sample-shuffle controls average 1.18\% for S and 0.96\% for L,
both near the 1\% chance level. Each model size uses one trained backbone,
and the repeated runs jointly vary recovery and probe randomness.
These experiments examine local score separation and class readout on the
retained Q/K interface, rather than full-model classification performance.

\paragraph{Matched finite-precision scores.}
We use the cached final-layer Q/K counts of SDT-V3-L and the eight zero-based
query indices $\{1,16,28,54,74,93,97,119\}$ that reproduce
Table~\ref{tab:realdata-layer-loss}. Each recovery seed uses the same 2,000
test images, eight heads and 196 keys, giving 128,000 query rows. We apply
the same conversion to the completed FP64 scores under all three maps, with
no condition-specific rescaling. BF16 conversion goes through FP32 with
round-to-nearest-even. In zero-point notation, the archived additive scalar
offset $a$ gives $q+a\mathbf 1$, or equivalently $q-\alpha\mathbf 1$ with
$\alpha=-a$ (likewise for $k$).

\setcounter{table}{6}
\begin{table}[htbp]
\centering
\caption{Mean normalized distinct-key loss after score rounding. We use the
same key deduplication, within-image averaging and three recovery seeds as in
Table~\ref{tab:realdata-layer-loss}.}
\label{tab:precision}
\small
\begin{tabular}{@{}lrrr@{}}
\toprule
Score format & Raw & Scalar & Vector \\
\midrule
FP64 & 0.8696 & 0.4366 & 0 \\
FP32 & 0.8696 & 0.4366 & $3.67\times10^{-6}$ \\
FP16 & 0.8696 & 0.4657 & 0.0415 \\
BF16 & 0.8696 & 0.5858 & 0.2292 \\
\bottomrule
\end{tabular}
\end{table}

The FP64 baseline reproduces the final-layer raw and scalar entries
($0.870/0.437$) at the precision of Table~\ref{tab:realdata-layer-loss}.
Vector recovery has the lowest loss in each format for all three seeds. The
zero measured vector loss applies to FP64 score equality; the lower-precision
rows isolate rounding after score calculation.

\paragraph{Survival through the frozen block and fixed classifier.}
For the final block of SDT-V3-L, we take the first held-out image in each of
the 100 probe classes. We obtain $Q,K,V$ together in a fresh CPU forward pass;
some Q/K coordinates differ from the cache used for Table~\ref{tab:precision}.
For each image and head, we take one of the eight query positions above,
rotating by image and head. Among pairs of key positions with different key
vectors and equal raw scores, we sample one pair uniformly before inspecting
$V$ or the recovered scores. This gives 800 pairs, reused across the three
recovery seeds.

Within each score map we swap only these two entries in one row, holding all
other scores, values, residual inputs and weights fixed. Count-space scores
are divided by 16 to restore the native Q/K scale and cast to FP32 before
aggregation. The downstream computation includes the original attention
scale, MultiSpike, projection, residual path, MLP, pooling, final spike and
fixed 1,000-class head. For all 100 images the raw replay reproduces the
original post-attention spikes and classifier inputs of the same forward pass.

\begin{table}[htbp]
\centering
\caption{Number of single-row swaps that change each observation. A logit
change means a maximum absolute difference above $10^{-6}$.}
\label{tab:score-swap}
\small
\begin{tabular}{@{}lrrrrrr@{}}
\toprule
Map & Swaps & Score row & $SV$ (exact / FP32) & MultiSpike & Logits & Top-1 \\
\midrule
Raw    & 800   & 0     & 0 / 0         & 0  & 0  & 0 \\
Scalar & 2,400 & 2,181 & 1,902 / 1,995 & 29 & 8  & 1 \\
Vector & 2,400 & 2,400 & 2,088 / 2,183 & 54 & 14 & 0 \\
\bottomrule
\end{tabular}
\end{table}

At fixed $V$, swapping entries $j,k$ changes the aggregate before scaling by
$(s_j-s_k)(v_k-v_j)$. FP32 accumulation produces additional numerical
differences for some algebraically identical aggregates; all merge at
MultiSpike. Of the 2,400 score distinctions recovered by vector shifts,
$87.0\%$ survive aggregation algebraically, $2.25\%$ change a post-attention
spike, and $0.58\%$ change the classifier logits. All 2,400 top-1 predictions
are unchanged. These counts measure the original classifier's sensitivity
to a local score swap on a given image.

\FloatBarrier

\subsection{Exact comparisons in small parameterized LIF networks}
\label{app:b7}
\subsubsection{Trace and output assignments under a variable readout}
\label{app:b7-output}

On $N=4$ or $6$ ordered scalar inputs, each input supplies one token and one
dot score. Each two-neuron $T=1$ branch has the threshold patterns counted
in Table~\ref{tab:image-cap}. We either fix the raw query to zero and vary K,
or vary both branches independently. For $s=(q+c_Q)^\top(k+c_K)$ the additive
offsets $(64c_Q,64c_K)$ are $((0,0),(0,0))$, $((7,7),(31,31))$ and
$((7,19),(31,47))$ for raw, scalar and vector scores. We enumerate every
complete score trace by integer arithmetic. For each trace, allowing all
affine binary readouts $\mathbf 1\{as+b\ge0\}$ amounts to enumerating the
cuts between its distinct ordered scores, both orientations and both constants.
We count distinct output assignments over the union of these readouts.

\begin{table}[htbp]
\centering
\caption{Exact assignments over $N$ inputs. Each triplet is ordered raw / scalar / vector.}
\label{tab:output-capacity}
\small
\begin{tabular}{@{}lrcrr@{}}
\toprule
Branches & $N$ & Score traces & Binary outputs & $2^N$ \\
\midrule
Silent query    & 4 & 1 / 33 / 64          & 2 / 14 / 14  & 16 \\
Silent query    & 6 & 1 / 73 / 144         & 2 / 32 / 32  & 64 \\
Independent Q/K & 4 & 51 / 1,662 / 4,096   & 16 / 16 / 16 & 16 \\
Independent Q/K & 6 & 183 / 8,720 / 20,736 & 62 / 62 / 62 & 64 \\
\bottomrule
\end{tabular}
\end{table}

A single all-zero raw trace admits two constant outputs as the readout bias
varies. Corollary~\ref{cor:apx-output} fixes the output map. With the silent
query, recovery adds realizable output assignments. With independent Q/K, all
three maps cover every four-input binary labeling. On six inputs the four
threshold neurons permit at most four changes along the input order. Only the
two alternating labelings violate this constraint, and each score map realizes
all 62 remaining labelings. Requiring every query to be nonzero gives the same
output sets in the independent-branch comparison.

\subsubsection{Local envelope attainment without slot tags}
\label{app:b7-lif}

Consider independent two-neuron Q/K branches on $x=0,1$, now used as two
tokens of one region, $(m,s)=(1,2)$. For a soft-reset LIF neuron with $T=2$,
threshold one, $u_0=0$, constant drive $z=wx+b$ and leak $\beta\in(0,1]$, the
two-step count is
\[
C_\beta(z)=
\begin{cases}
0,&z<1/(1+\beta),\\
1,&1/(1+\beta)\le z<1,\\
2,&z\ge1.
\end{cases}
\]
Below threshold at step one, the second pre-reset potential is $(1+\beta)z$.
After a first spike it is $(1+\beta)z-\beta\ge1$. For prescribed drives
$z_0,z_1$, the shared parameters $b=z_0$ and $w=z_1-z_0$ realize both drives.
Choosing them from the three nonempty intervals realizes all nine count
assignments per neuron, 81 assignments per branch and 6,561 joint Q/K
assignments. The exact global exposure cap is five (four distinct threshold
cuts are attainable); both it and the nominal cap of seven are inactive on
two slots.

We fix $(128c_Q,128c_K)$ to $((0,0),(0,0))$, $((1,1),(9,9))$ and
$((1,3),(9,27))$ in the three conditions. For the vector offsets the integer
score is $128^2 S=128^2q^\top k+128(k_1+3k_2+9q_1+27q_2)+90$. The four
ternary coordinates have a unique base-three code in $[0,80]$, so the
low-order term uniquely identifies the operand pair. Exact integer enumeration
gives 8, 39 and 81 product classes, respectively. On two slots $L_{QK}=6,561$
and $L_S$ is the fourth power of the corresponding class count.

\begin{table}[htbp]
\centering
\caption{Complete score matrices for the two-input LIF head, $(m,s)=(1,2)$.}
\label{tab:lif-attainment}
\small
\begin{tabular}{@{}lrrrl@{}}
\toprule
Map & Product classes & $\Dreal$ & $\Dcap$ & Active budget \\
\midrule
Raw    & 8  & 976   & 4,096 & Score \\
Scalar & 39 & 2,961 & 6,561 & Branch \\
Vector & 81 & 6,561 & 6,561 & Branch \\
\bottomrule
\end{tabular}
\end{table}

On two slots, raw scores are score-limited and both recoveries are branch-limited.
Vector recovery attains the envelope exactly. As controls, we use
$x=0,\ldots,ms-1$ with $(m,s)=(1,3),(2,2),(1,4)$. Vector recovery preserves
all $83{,}521$ realizable joint assignments on three slots (envelope
$531{,}441$) and all $531{,}441$ on four slots in both groupings (envelope
$43{,}046{,}721$). We checked the assignments with rational parameter witnesses
in the original recurrence for $\beta\in\{1/4,1/2,1\}$. This tag-free result
concerns one head. At network level Corollary~\ref{cor:apx-near-tight} gives
a tagged construction attaining at least $1-ms/D$ of the upper exponent for
$D>ms$.
\end{document}